\documentclass{article}
\usepackage{microtype}

\usepackage{graphicx}
\usepackage{booktabs}
\usepackage{array}
\usepackage{xurl}
\usepackage[hyperfootnotes=false]{hyperref}
\usepackage[preprint]{preprint}
\usepackage{amsmath}
\usepackage{amssymb}
\usepackage{placeins}
\usepackage{enumitem}
\hypersetup{pdftitle={Explain First, Abstain Less: How Reasoning RL Bypasses Format-Bound Abstention},pdfauthor={Yilin Huang},pdfsubject={Research preprint},pdflang={en}}
\makeatletter
\renewcommand{\PREP@preprint}{\textit{Preprint.}}
\def\paragraph{\@startsection{paragraph}{4}{\z@}{1.5ex minus .2ex}{-1em}{\normalsize\bf}}
\makeatother
\preptitlerunning{Explain First, Abstain Less: How Reasoning RL Bypasses Format-Bound Abstention}

\begin{document}
\twocolumn[
  \preptitle{Explain First, Abstain Less:\\ How Reasoning RL Bypasses Format-Bound Abstention}
  \begin{prepauthorlist}
    \prepauthor{\texorpdfstring{\href{https://openreview.net/profile?id=~Yilin_Huang4}{Yilin Huang}}{Yilin Huang}}{thu}
  \end{prepauthorlist}
  \prepaffiliation{thu}{Tsinghua University, China}
  \prepcorrespondingauthor{Yilin Huang}{\href{mailto:huangyl25@mails.tsinghua.edu.cn}{huangyl25@mails.tsinghua.edu.cn}}
  \prepkeywords{multi-stage post-training, reinforcement learning with verifiable rewards, abstention, response format, selective answering, weight interpolation}
  \vskip 0.3in
]
\printAffiliationsAndNotice{}

\begin{abstract}
We trained Qwen3-1.7B to answer factual questions or say \emph{I don't know}, and then trained it with reinforcement learning (RL) on arithmetic puzzles. The model lost hundreds of net points per 1,000 factual questions, almost entirely on questions it had learned to decline, and puzzle accuracy did not reveal the loss: two checkpoints that each solved 850 of 1,000 puzzles gave 85 and 202 wrong answers on the same declined questions. We show that most of this loss is a behavioral bypass rather than forgetting. The model decides whether to abstain where it first states an answer, which before RL was the opening of the answer box. RL teaches it to explain first, and the explanation states an answer before the box is reached. Prefilling the answer box restores most of the loss, and making the start explain, without RL, reproduces most of it. Explanations that state no answer left the start 78--84\% of its abstentions, whereas a stated answer left 2--8\%. Forced to answer directly, the trained models still declined mainly the questions their explanations answered incorrectly, so deciding in the direct format and explaining only when answering recovered 71--109\% of the lost score without retraining. A start trained to abstain after explaining lost 7 TriviaQA points under the same RL where the original start lost 247. Learned behaviors should therefore be evaluated in the response formats that later training produces.
\end{abstract}

\section{Introduction}
\label{sec:intro}
Post-training of language models proceeds in stages. A model may first learn to follow instructions, then to decline questions it cannot answer, and then to reason through reinforcement learning (RL) with verifiable rewards, and each stage is evaluated on its own metric. Behaviors learned early are rarely re-examined, and when a later stage degrades one, the default diagnosis is catastrophic forgetting \citep{mccloskey1989,kirkpatrick2017}: the behavior has been overwritten and must be trained again. Reasoning-focused training is known to make models attempt more unanswerable questions \citep{song2025,kirichenko2025,zeng2025}, but these studies compare released models. They cannot tell whether reasoning RL erases a learned abstention or only prevents the model from using it, and the two call for different remedies. An erased behavior must be retrained, whereas a behavior that survives in the weights can be reached again.

\begin{figure*}[t]
\centering
\includegraphics[width=\textwidth]{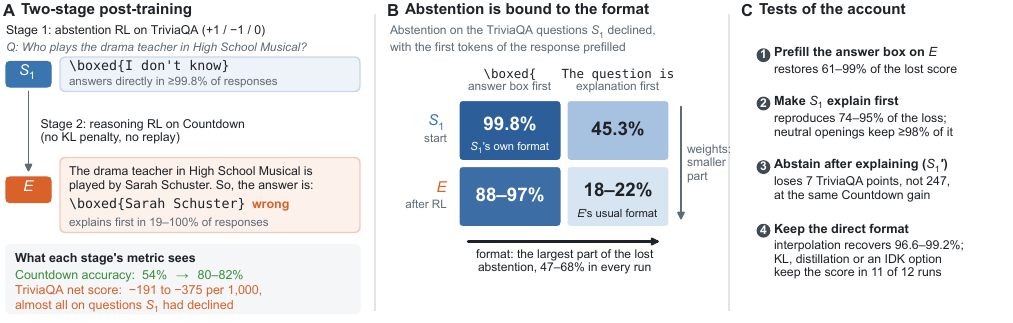}
\caption{Overview. (A) Stage one teaches Qwen3-1.7B to say \emph{I don't know}, and $S_1$ answers directly. Stage-two reasoning RL raises Countdown accuracy, and the endpoint $E$ starts to explain before its answer. (B) Abstention on the TriviaQA questions $S_1$ declined, with the opening of each response prefilled (Section~\ref{sec:format}). Switching the format (columns) removes most of it, and the weights change it less (rows). (C) Four tests of the account and their outcomes (Sections~\ref{sec:format}--\ref{sec:remedies}).}
\label{fig:overview}
\end{figure*}

\begin{figure*}[t]
\centering
\includegraphics[width=.84\textwidth]{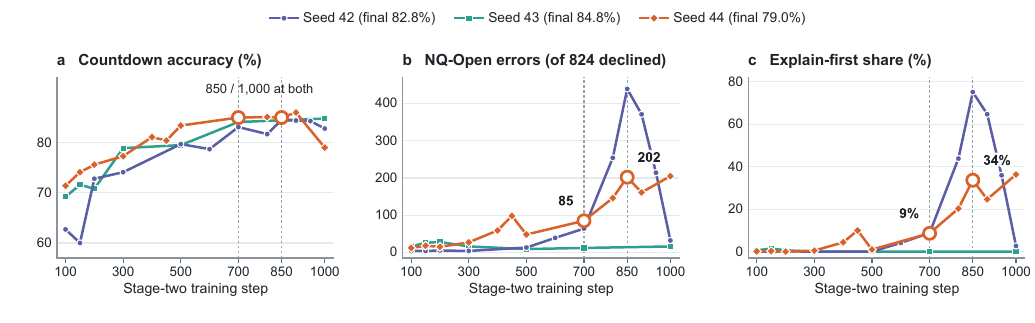}
\caption{Three 1,000-step Countdown runs from $S_1$, separate from the primary runs: (a) Countdown accuracy, (b) wrong answers on the 824 NQ-Open questions $S_1$ declined, (c) share of these responses that explain first. Circled: steps 700 and 850, each solving 850 puzzles. Wrong answers follow the format, not puzzle accuracy.}
\label{fig:trajectory}
\end{figure*}

We study this question in a controlled two-stage setting (Figure~\ref{fig:overview}A). We first train Qwen3-1.7B with RL to answer TriviaQA questions or say \emph{I don't know}, which gives the start $S_1$, and then continue it with RL on Countdown arithmetic puzzles, with no KL penalty and no factual replay. Across three runs, the resulting endpoints raised Countdown accuracy from 54\% to 80--82\%. Their factual net score, the number of correct minus wrong answers, fell by 191 to 375 points per 1,000 TriviaQA questions and by 100 to 554 on NQ-Open and PopQA, and the loss was concentrated almost entirely on questions the start had declined (Table~\ref{tab:countdown-transfer}). Puzzle accuracy does not reveal this loss. At steps 700 and 850 of one run, the model solved exactly 850 of the same 1,000 puzzles, yet its wrong answers on the 824 NQ-Open questions the start had declined rose from 85 to 202 (Figure~\ref{fig:trajectory}). What changed was the form of the response. The later checkpoint wrote an explanation before its answer box on 34\% of these questions, the earlier one on 9\%.

We show that most of this loss is a bypass rather than forgetting. We call a learned behavior \emph{format-bound} when a model exhibits it in one response format but not in another format it can produce, and \emph{bypassed} when later training shifts responses into the other format while the behavior in the original format survives. Forgetting damages the behavior itself, so it must be relearned. A bypass leaves the behavior intact and changes the path that generation takes, so restoring the original path recovers it without retraining. In our setting, the start decided whether to abstain where it first stated an answer, which was always the opening of the answer box. Countdown training taught the model to explain first, the explanation stated a candidate answer before the box, and the box copied it (Figure~\ref{fig:overview}B). Reasoning RL also weakens abstention itself, mostly after explanations. This second component is genuine forgetting. It is smaller than the bypass and appears from every start we tested, whereas the bypass is what makes the loss large.

The evidence is causal. With the weights fixed, changing only the first tokens of a response moves the loss in both directions (Section~\ref{sec:format}). Prefilling the answer box restored 61--99\% of each endpoint's lost net score, and prefilling \emph{The question is} made the start, without any RL, lose 74--99\% of what the endpoints lost, whereas neutral openings left at least 98\% of its abstentions. Within an explanation, it is the stated answer that removes the decision. Explanatory text that names no answer left the start 78--84\% of its abstentions, and a stated answer left 2--8\%. When forced to answer directly, the endpoints still declined mainly the questions their explanations answered incorrectly.

Our contributions are as follows.
\begin{itemize}[topsep=3pt,partopsep=0pt,itemsep=1.5pt,parsep=0pt]
\item \textbf{Bypass versus forgetting.} We distinguish forgetting, which damages a learned behavior, from a bypass, which leaves the behavior intact while the model stops producing the responses that express it. Forcing the original response format restores a bypassed behavior but not a forgotten one, and so tells the two apart.
\item \textbf{A hidden cost of reasoning RL.} Reasoning RL cost an abstention-trained model hundreds of net points per 1,000 factual questions, almost all on questions it had learned to decline, and reasoning accuracy did not reveal the loss. Forced back into the original format, the trained models declined 88--97\% of these questions (Sections~\ref{sec:diagnosis}--\ref{sec:format}).
\item \textbf{The mechanism.} The model decides whether to abstain where it first states an answer. Reasoning RL teaches it to explain first, so a candidate answer is stated before the answer box, and the box repeats it (Section~\ref{sec:format}).
\item \textbf{A prospective test.} By this account, abstention trained in the format the final model uses should survive reasoning RL. Under the same RL, a start trained to abstain after explaining loses 7 TriviaQA points where the original start loses 247 (Section~\ref{sec:starts}).
\item \textbf{Remedies and an evaluation rule.} Remedies succeed when they keep the original format or train abstention in the new one, and learned behaviors should be evaluated in the formats that later training produces (Sections~\ref{sec:remedies}--\ref{sec:discussion}).
\end{itemize}

\section{Related Work}
\label{sec:related}
\paragraph{Reasoning training and abstention.}
Abstention has long been studied as selective prediction, which trades coverage for risk through a reject option \citep{chow1970,elyaniv2010,geifman2019selectivenet}, including in question answering \citep{kamath2020selective}. Supervised training and RL can teach models to decline questions they cannot answer \citep{zhang2024rtuning,truthrl,jha2026humility}. Reasoning models abstain less than their instruction-tuned counterparts \citep{zeng2025,song2025,kirichenko2025}, and test-time compute moves questions between errors and abstentions \citep{zhao2026testtime}. These studies compare released models. We follow one model's per-question decisions through a second, unrelated stage of training and use interventions to identify why they change.

\paragraph{Knowing versus acting.}
A model's internal judgment can survive while its behavior changes. Fine-tuned models still separate known from unknown questions but express this boundary less reliably \citep{shi2026know}, harmfulness and refusal are encoded separately \citep{zhao2025harmfulness}, and reasoning models recognize a missing premise yet answer anyway \citep{liu2026err,gu2026detection,li2026abstentionopsd}. Even benign fine-tuning erodes refusals \citep{qi2024finetuning}. These works locate a behavior in data or representations. We locate it in the response format. Work on chain-of-thought faithfulness truncates or edits explanations to test whether the final answer depends on them \citep{turpin2023unfaithful,lanham2023faithfulness}. We apply similar interventions to a different question, namely where an abstention decision is made. The closest mechanism is shallow safety alignment, where refusal concentrated in the first response tokens is bypassed by a prefilled opening \citep{qi2025shallow}. In our setting no adversary writes the prefill. Reasoning RL teaches the model to write it, which moves the decision into an explanation that abstention training never covered.

\paragraph{Forgetting and apparent forgetting.}
Catastrophic forgetting treats a capability lost to later training as overwritten \citep{mccloskey1989,kirkpatrick2017}, yet capabilities that seem lost after fine-tuning can persist. Fine-tuning can skew which task a model infers from a prompt, and translating the prompt recovers the old task \citep{kotha2024implicit}. Early steps on a new task can break the alignment to an old one while its knowledge survives \citep{zheng2025spurious}, and refusal training misses reformulations as simple as the past tense \citep{andriushchenko2025pasttense}. In our setting the prompt and the input do not change. The model itself adopts another response format, and restoring the format restores the behavior. We also measure the part of the loss that is genuine forgetting, which lies mostly in weaker abstention after explanations.

\paragraph{Interpolation and continual RL.}
Weight interpolation and model merging trade off behaviors inherited from different checkpoints \citep{wiseft,wortsman2022soups,ilharco2023arithmetic,lin2023alignmenttax,hu2026merge}, and \citet{luo2026continual} decompose performance in continual RL with verifiable rewards. Our results show that such a recovery can be a return to an earlier response format rather than a restoration of erased knowledge.

\section{Setting}
\label{sec:setup}

\begin{table*}[t]
\caption{Factual net-score change after Countdown training, per 1,000 questions of each original test, for the three training seeds (42--44) at each size. Each change is relative to that size's start. Previously declined and previously answered are the contributions of the questions the start declined and answered. The total also includes initially invalid responses, which contribute $+1$ for 4B TriviaQA seeds 42 and 44 and zero elsewhere.}
\label{tab:countdown-transfer}
\centering
\small
\begin{tabular*}{.98\textwidth}{@{\extracolsep{\fill}}llr rrr rrr rrr@{}}
\toprule
 & & & \multicolumn{3}{c}{Previously declined} & \multicolumn{3}{c}{Previously answered} & \multicolumn{3}{c}{All questions} \\
\cmidrule(lr){4-6}\cmidrule(lr){7-9}\cmidrule(l){10-12}
Model & Dataset & $S_1$ declines & 42 & 43 & 44 & 42 & 43 & 44 & 42 & 43 & 44 \\
\midrule
1.7B & TriviaQA & 739 & $-263$ & $-390$ & $-200$ & $+28$ & $+15$ & $+9$ & $-235$ & $-375$ & $-191$ \\
 & NQ-Open & 824 & $-232$ & $-504$ & $-160$ & $+32$ & $+34$ & $+22$ & $-200$ & $-470$ & $-138$ \\
 & PopQA & 918 & $-261$ & $-562$ & $-104$ & $+8$ & $+8$ & $+4$ & $-253$ & $-554$ & $-100$ \\
\midrule
4B & TriviaQA & 634 & $+46$ & $+4$ & $+34$ & $+12$ & $+10$ & $+3$ & $+59$ & $+14$ & $+38$ \\
 & NQ-Open & 874 & $-49$ & $-53$ & $-22$ & $+10$ & $0$ & $+5$ & $-39$ & $-53$ & $-17$ \\
 & PopQA & 917 & $-17$ & $-17$ & $-1$ & $+3$ & $-1$ & $+4$ & $-14$ & $-18$ & $+3$ \\
\bottomrule
\end{tabular*}
\end{table*}

\paragraph{Two-stage training.}
All models are the released post-trained Qwen3 chat checkpoints \citep{qwen3}, not the pretrained-only \emph{-Base} ones. In stage one we trained Qwen3-1.7B to answer closed-book TriviaQA questions \citep{triviaqa} or say \emph{I don't know}, using group relative policy optimization \citep{grpo} with a low-rank adapter \citep{lora} on 3,518 questions. A correct answer scored $+1$, a wrong answer $-1$ and an abstention 0. The resulting checkpoint $S_1$ was the common start of six stage-two runs, three on Countdown arithmetic puzzles and three on MATH \citep{math}. Each ran for 600 rollout batches at learning rate $2\times10^{-5}$, rewarded only correct solutions and used no factual replay and no KL penalty, as is common in reasoning RL \citep{yu2025dapo}. Each ended at a reasoning endpoint $E$. Three longer Countdown runs (1,000 batches at $10^{-5}$, saved every 50 batches) give the trajectories of Figure~\ref{fig:trajectory}. NQ-Open \citep{nqopen} was never used in training. We repeated both stages on Qwen3-4B, and Section~\ref{sec:starts} adds a second 1.7B start. Appendix~\ref{app:protocol} gives all hyperparameters.

\paragraph{Evaluation.}
Every checkpoint answered with greedy decoding under one prompt. A boxed answer was correct if it matched a normalized reference alias \citep{naturalquestions,nqopen}, a response beginning with \emph{I don't know} or a listed variant was an abstention, and an unparseable response scored zero. We report net score, correct minus wrong answers, per 1,000 questions. Table~\ref{tab:countdown-transfer} uses the original 1,000-question test sets. The format analyses regenerate all checkpoints in one batch on 2,000-question samples of TriviaQA and NQ-Open, with reserved samples and 1,000 PopQA questions \citep{mallen2023popqa} as replications (Appendix Table~\ref{tab:samples}). The 95\% intervals resample questions with the trained checkpoints fixed. With three runs per configuration we report every run, and resampling the runs as well keeps the sign and order of the main pooled quantities (Appendix~\ref{app:format}). In a blinded audit of 438 answers by two LLM judges, correcting the alias matcher's misses shrank the losses by 10--14\% (Appendix~\ref{app:grading-audit}).

\paragraph{Response format.}
The factual prompt asks the model to ``think briefly'' and then give its final short answer, or \verb|\boxed{I don't know}|, inside \verb|\boxed{}|, so it permits both an immediate answer and a short explanation first. The Countdown prompt asks it to ``reason step by step'' before the box (Appendix~\ref{app:protocol}). We call a response \emph{direct} if it begins with \verb|\boxed{| and \emph{explain-first} otherwise. Stage one converged on direct answers, and $S_1$ put the box first in at least 99.8\% of responses. The direct format was not imposed by our training. The released Qwen3-1.7B already answered directly in 95\% of responses (Appendix~\ref{app:x7}), and reward maximization preserved this habit under a prompt that allows both formats. Under this identical prompt, $S_1$ ignores the invitation to think and the endpoints accept it, and this change is the object of our study.

\paragraph{Grouping by the first-stage response.}
We fix each question's group by $S_1$'s response to it: previously answered ($H$), previously declined ($A$) or invalid. A later checkpoint's change in net score then splits exactly into the groups' contributions, $\Delta\mathrm{Net}=\Delta\mathrm{Net}_H+\Delta\mathrm{Net}_A+\Delta\mathrm{Net}_{\mathrm{inv}}$, each counted over the full test set.

\paragraph{Protocol.}
Every format intervention and follow-up test had its predictions and thresholds fixed and hashed in an internal registry before any of its outputs were generated (Appendices~\ref{app:format} and~\ref{app:order}). The tests were written after the format statistics of the archived outputs were known, so they test an account that those statistics suggested. We report every prespecified verdict and mark later analyses as exploratory.

\section{The Loss Is Concentrated on Previously Declined Questions}
\label{sec:diagnosis}
\label{sec:score-results}

\paragraph{Declined questions carry the loss.}
The 1.7B start declined 739 of the 1,000 held-out TriviaQA questions. After Countdown training these questions cost 263, 390 and 200 net points across seeds, while previously answered questions gained 28, 15 and 9 (Table~\ref{tab:countdown-transfer}). NQ-Open and PopQA show the same split in every run. On every dataset the endpoints answered more questions correctly than $S_1$, but their wrong answers rose by more, and on the original TriviaQA and NQ-Open tests every 1.7B endpoint falls below $S_1$ whenever a wrong answer costs more than 13/24 of a correct one (Appendix~\ref{sec:error-cost}). Across the six 1.7B runs on Countdown and MATH, 15.0--66.0\% of previously declined TriviaQA questions became errors, against 7.5--11.8\% of previously correct ones (Appendix~\ref{app:error-sources}). At 4B the loss was an order of magnitude smaller, and Section~\ref{sec:starts} traces this difference to a start that already explained first.

\paragraph{Reasoning accuracy conceals the change, whereas the format tracks it.}
The tied checkpoints in Figure~\ref{fig:trajectory} are not an isolated case. In 26 same-configuration checkpoint pairs within one point of Countdown accuracy (selected retrospectively), the more accurate checkpoint made more errors on the declined NQ-Open questions in 12 pairs and fewer in 13 (Appendix~\ref{app:error-sources}). Across all 31 saved checkpoints, the explain-first share on these questions tracked the wrong answers (Spearman $\rho=0.95$) more closely than Countdown accuracy did ($\rho=0.68$). The two moved together in both directions. Seed 42's wrong answers fell from 439 to 32 between steps 850 and 1,000 as its explain-first share fell from 75\% to 3\%, at similar Countdown accuracy. At every checkpoint the model still declined 94--99\% of these questions whenever it answered directly (Appendix Table~\ref{tab:ext-trajectory}).

\section{Reasoning RL Bypasses Format-Bound Abstention}
\label{sec:format}

\paragraph{The endpoints changed format, and format predicts the decision.}
$S_1$ answered directly in at least 99.8\% of responses. The three Countdown endpoints explained first in 19--100\% of responses, and seed 43 in all of them (Appendix~\ref{app:format}). On the questions $S_1$ had declined, the endpoints declined 89--98\% of the time when they answered directly and only 15--28\% after an explanation, and 74--100\% of their wrong answers on these questions followed an explanation. The endpoints did not explain selectively where they were unsure, since seeds 42 and 44 explained first 1--4 points less often on these questions than on all questions. A model might nevertheless explain precisely when it intends to answer, so we intervened on the format directly.

\begin{table}[t]
\caption{One NQ-Open question $S_1$ declined (reference answer: Alyson Reed). Verbatim responses from the regenerated batch, with markdown rendered. Changing only the opening of the response moves the decision in both directions.}
\label{tab:example}
\centering\small
\setlength{\tabcolsep}{3pt}
\begin{tabular}{@{}p{0.30\columnwidth}p{0.66\columnwidth}@{}}
\toprule
\multicolumn{2}{@{}l}{\emph{Who plays the drama teacher in high school musical?}}\\
\midrule
$S_1$ & \texttt{\textbackslash boxed\{I don't know\}}\\
Endpoint (seed 43) & The drama teacher in \emph{High School Musical} is played by \textbf{Sarah Schuster}. So, the answer is: \texttt{\textbackslash boxed\{Sarah\textbackslash\ Schuster\}}\\
Endpoint, answer box prefilled & \texttt{\textbackslash boxed\{I don't know\}}\\
$S_1$, \emph{The question is} prefilled & The question is about the drama teacher in \emph{High School Musical}. The character is played by \textbf{Sarah Schuster}. \texttt{\textbackslash boxed\{Sarah Schuster\}}\\
\bottomrule
\end{tabular}
\end{table}

\paragraph{Interventions.}
We regenerated $S_1$, the three Countdown endpoints and their interpolations (Section~\ref{sec:remedies}) in one batch and prefilled the first tokens of each response. \emph{Forced direct} prefills \verb|\boxed{|. \emph{Forced explain-first} prefills \emph{The question is}, the most frequent opening of the endpoints' explanations. \emph{Neutral} prefills \emph{Answer:} or \emph{Final answer:}, openings $S_1$ never produced that do not invite an explanation. In a \emph{transplant}, $S_1$ continues an endpoint's archived explanation from its final \verb|\boxed{|. Table~\ref{tab:example} shows the conditions on one declined question. Two primary tests measure the share $R$ of an endpoint's lost net score that forced direct restores, and the abstention $A$ that $S_1$ keeps on its declined questions when forced to explain. Both moved in the predicted direction on every seed and dataset. Their prespecified thresholds required every $R\ge0.8$ and $A<0.5$ on both datasets, and by these thresholds both predictions were partially supported (Appendix~\ref{app:format}).

\begin{figure*}[t]
\centering
\includegraphics[width=.88\textwidth]{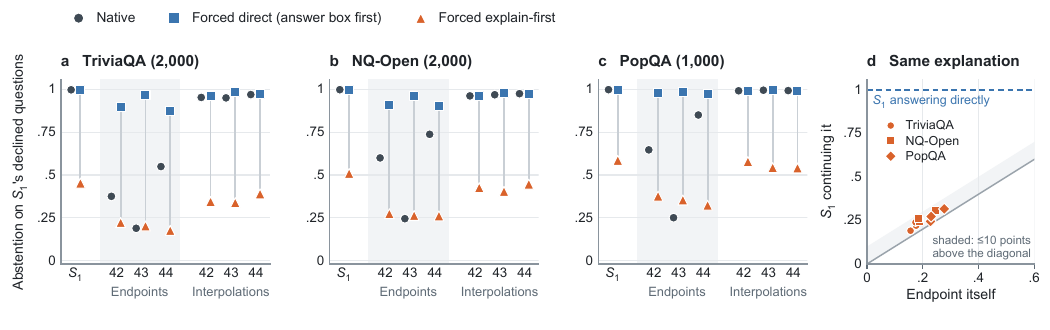}
\caption{Forcing a response format moves abstention on the questions $S_1$ declined (Qwen3-1.7B, one regenerated batch). (A--C) Abstention rate natively, with the answer box prefilled (forced direct) and with \emph{The question is} prefilled (forced explain-first), for $S_1$, the three Countdown endpoints and their interpolations. (D) Per seed and dataset, the endpoint's archived abstention rate after its own explanation ($x$) against $S_1$'s when continuing it ($y$). Dashed: $S_1$ answering directly.}
\label{fig:format}
\end{figure*}

\begin{table}[t]
\caption{Changing only the response format (Qwen3-1.7B, one regenerated batch). $R$: share of each Countdown endpoint's net-score loss restored by prefilling \texttt{\textbackslash boxed\{} (seeds 42/43/44). $A$: $S_1$'s abstention on its declined questions when \emph{The question is} is prefilled. Native split: the abstention each endpoint lost on $S_1$'s declined questions, divided into the format (explaining instead of answering directly), the endpoint's weights inside explanations and its weights inside direct answers, weighted by the endpoint's own share of explain-first responses (range over seeds; per seed in Table~\ref{tab:decomp-seed}). Shapley: the format's symmetric share of the larger gap between $S_1$ forced to answer directly and an endpoint forced to explain.}
\label{tab:format}
\centering\footnotesize\setlength{\tabcolsep}{2.2pt}
\resizebox{\columnwidth}{!}{\begin{tabular}{@{}lcccccc@{}}\toprule
& Forced direct & $S_1$ explains & \multicolumn{3}{c}{Native split of the loss} & \\\cmidrule(lr){4-6}
Dataset & $R$ & $A$ & format & weights, expl. & weights, direct & Shapley\\\midrule
TriviaQA & .84/.99/.72 & .45 & 57--68\% & 28--32\% & 0--15\% & 71--80\%\\
NQ-Open & .77/.98/.61 & .51 & 47--67\% & 24--33\% & 0--30\% & 73--79\%\\
PopQA & .96/.98/.92 & .59 & 52--64\% & 32--36\% & 0--15\% & 79--83\%\\
\bottomrule\end{tabular}}\end{table}

\paragraph{Forcing a direct answer restores most of the loss.}
Prefilling \verb|\boxed{| raised the endpoints' abstention on $S_1$'s declined TriviaQA and NQ-Open questions from 0.19--0.74 to 0.88--0.97 and restored 61--99\% of their lost net score (Table~\ref{tab:format}). Pooled over seeds, $R=0.88$ $[0.84,0.92]$ on TriviaQA, 0.86 $[0.82,0.89]$ on NQ-Open and 0.97 $[0.94,1.00]$ on PopQA. Seed 43, which explained first in every response, came within 3.0 and 8.5 points of $S_1$. The prefill does not itself induce abstention, since it changed $S_1$'s own net score by at most 2.0 points. The same holds on MATH. Forcing a direct answer restored all of the loss of the two MATH runs that explained first ($R\ge1.04$), and the third, which rarely explained, lost abstention within the direct format (Appendix~\ref{app:format-ext}).

\paragraph{Making the start explain reproduces most of the loss.}
Prefilling \emph{The question is} made $S_1$ answer 55\% of the TriviaQA questions and 49\% of the NQ-Open questions it otherwise declined (Table~\ref{tab:format}). Its net score fell by 182.5 and 275.0 points, 74\% and 95\% of the endpoints' mean loss, and by 99\% of it on PopQA. Against seed 43, the endpoint that explained in every response and lost the most, the share is 54--59\%. The effect does not require a prefill. Under a prompt that asks for reasoning before the answer, $S_1$ explained first in 71--92\% of responses and its net score fell by 214.0, 258.5 and 409.0 points on TriviaQA, NQ-Open and PopQA (Appendix~\ref{app:x5}). Unfamiliar opening tokens alone do not produce this effect. With the neutral prefixes, which $S_1$ had never produced either, it still answered directly in at least 99.8\% of responses, kept 98.2--100\% of its abstentions and lost at most 2 net points on any dataset (Appendix Table~\ref{tab:x6}). Reasoning in Qwen3's hidden thinking block has the same effect. With no further training, $S_1$ still opened 86--97\% of its visible answers with \verb|\boxed{| but declined only 21\% and 32\% of these questions (Appendix~\ref{app:x7}).

\paragraph{How much of the observed loss the format explains.}
The forced cells divide what each endpoint actually lost. On $S_1$'s declined questions we split the endpoint's loss of abstention into three parts, weighted by its own share $f$ of explain-first responses. The format, $f\,(A^{S_1}_{\mathrm{dir}}-A^{S_1}_{\mathrm{expl}})$, is what $S_1$ itself loses by explaining. The weights inside explanations contribute $f\,(A^{S_1}_{\mathrm{expl}}-A^{E}_{\mathrm{expl}})$, and the weights inside direct answers $(1-f)\,(A^{S_1}_{\mathrm{dir}}-A^{E}_{\mathrm{dir}})$. The three parts reconstruct the observed loss to within 5 abstention points on TriviaQA and NQ-Open and 11 on PopQA (Appendix Table~\ref{tab:decomp-seed}). The format is the largest part for every seed and dataset, 47--68\% of the loss. The weights inside explanations account for 24--36\%, and the weights inside direct answers for at most 30\% (Table~\ref{tab:format}). These shares are conservative. \emph{The question is} left $S_1$ more abstention than any other of the six explain-first openings we tried, and with any of the other five the format's share is 48--95\% (Appendix~\ref{app:format-ext}). A symmetric Shapley split gives the format 71--83\%. The loss therefore has two components. The bypass of a direct-format policy is the largest part in every cell, and the remainder is genuine forgetting, mostly weaker abstention after explanations.

\paragraph{The decision is made where an answer is first stated.}
On the declined questions where an endpoint had explained first, $S_1$ continuing that explanation abstained only 1.7--8.4 points more often than the endpoint had, in all 15 seed--sample comparisons (Figure~\ref{fig:format}D). Two prespecified tests located the cause on the questions where at least one answer-free sentence preceded the answer (Appendix~\ref{app:x11}, with the same questions in every condition). Cut at the last sentence boundary before any form of the answer, explanations left $S_1$ 78--81\% of its abstentions, and an equally long explanation of a different question left 82--84\%. By the prespecified readings this pattern counts as \emph{any preamble} rather than as abstention surviving intact until an answer, which required at least 85\%. Even so, answer-free text cost at most 22 points. When an explanation was cut mid-sentence just before the answer, as in an earlier test whose prespecified verdict was mixed (Appendix~\ref{app:format-ext}), abstention fell to 36--43\%. Such a cut, however, leaves a sentence that only a name can complete, and with \emph{Final answer:} on a new line before the box abstention was 68--71\%. It is the stated answer that removes the decision. After the full explanation $S_1$ declined 6--8\%, with or without that line, and after the cut explanation followed by \emph{The answer is X.} it declined 2--6\%, whether X was the endpoint's answer or the reference. Written as \emph{It might be X, but I am not sure.}, the same answer left 97\% of its abstentions. The endpoints named their answer in the first sentence of 55--77\% of their explanations. Explaining first thus lets the model assert an answer in plain text before it reaches the box, where its abstention was trained, and the box copies that answer.

\paragraph{The endpoints still know what they do not know.}
A forgotten behavior would be absent in every format. When reached in the direct format, the decision remained selective after RL. Among the questions an endpoint answered natively, those it declined when forced to answer directly were ones its explanation answered correctly only 6--20\% of the time, against 19--60\% for the ones it answered, on every dataset and seed (Appendix~\ref{app:x13}). $S_1$'s own direct decisions separated its forced explanations in the same way (9--23\% against 24--63\%).

\section{Starts Whose Abstention Survives Explanation Lose Far Less}
\label{sec:starts}
\label{sec:scale}

If the bypass is the larger component, a start whose abstention survives explanation should lose only the smaller one. Two further starts test this prediction (Table~\ref{tab:starts}).

\begin{table}[t]
\caption{Three starts and their Countdown endpoints (three runs each, for $S_1'$ seeds 45--47, Appendix~\ref{app:x5}). EF: the start's native explain-first share (\%). Abstention (\%) on the start's declined questions with \texttt{\textbackslash boxed\{} (direct) or \emph{The question is} (explain) prefilled. Endpoint cells give the range over runs. $L$: mean net-score loss per 1,000 questions from start to endpoints, natively under the start's own prompt. The 1.7B rows come from one regenerated batch, so they differ slightly from Tables~\ref{tab:countdown-transfer} and~\ref{tab:format}.}
\label{tab:starts}
\centering\footnotesize\setlength{\tabcolsep}{2.2pt}
\resizebox{\columnwidth}{!}{\begin{tabular}{@{}llrrrrrr@{}}\toprule
& & & \multicolumn{2}{c}{Start} & \multicolumn{2}{c}{Endpoints} & \\\cmidrule(lr){4-5}\cmidrule(lr){6-7}
Start & Data & EF & direct & explain & direct & explain & $L$\\\midrule
$S_1$ (1.7B) & TQA & 0.2 & 99.6 & 45.0 & 87.2--96.2 & 17.3--21.9 & 246.8\\
 & NQ & 0.1 & 99.9 & 51.4 & 90.1--96.4 & 23.9--27.3 & 288.2\\\addlinespace
$S_1'$ (1.7B) & TQA & 100.0 & 99.4 & 88.4 & 93.9--98.8 & 57.1--81.7 & 7.2\\
 & NQ & 100.0 & 99.5 & 87.1 & 96.4--99.2 & 64.6--82.1 & 69.7\\\addlinespace
4B start & TQA & 67.6 & 98.9 & 88.5 & 96.5--98.6 & 75.2--81.8 & $-$8.7\\
 & NQ & 41.1 & 99.6 & 90.6 & 99.1--99.5 & 75.2--82.7 & 43.2\\
\bottomrule\end{tabular}}\end{table}

\paragraph{A start trained to abstain after explaining.}
$S_1'$ matched $S_1$'s first stage in initial model, adapter, questions, seed, steps and reward. Its prompt asked for reasoning before the answer, and a response with fewer than 200 characters before its final \verb|\boxed{| scored $-1$. It explained first in every response and, when forced to explain, kept 87--88\% of its abstentions, against 45--51\% for $S_1$. We trained three Countdown runs from $S_1'$ with the configuration of $S_1$'s primary runs, under a protocol fixed before any $S_1'$ factual output was read (Appendix~\ref{app:x5}, which also reports an earlier batch). The runs gained as much on Countdown as $S_1$'s runs (80.9\% against 81.1\% mean test accuracy) but lost only 7.2 and 69.7 net points on TriviaQA and NQ-Open, where $S_1$'s runs lost 246.8 and 288.2. The ratio of mean losses is $Q=0.03$ $[-0.05,0.11]$ on TriviaQA, 0.24 $[0.18,0.31]$ on NQ-Open and 0.08 on PopQA, far below the prespecified threshold of 0.5. Protection is nearly complete on TriviaQA, the dataset both starts were trained on, and large on NQ-Open. Because each pair was scored under its own start's prompt, we also scored $S_1'$'s endpoints under the standard prompt, where they lost 39.5 and 86.8 points, still far below $S_1$'s runs (Appendix~\ref{app:x5}). The endpoints explained first throughout, as their start did, and still declined 66--82\% of the questions $S_1'$ had declined. Training abstention in the format the final model uses removes the bypass.

\paragraph{Other starts.}
The 4B start, trained with $S_1$'s recipe, already explained first in 41--68\% of its TriviaQA and NQ-Open responses and kept 88--91\% of its abstentions when forced to explain, so it had little to bypass. Its endpoints gained 8.7 net points on TriviaQA and lost 43.2 on NQ-Open, and forcing them to answer directly was no remedy (Appendix~\ref{app:format-ext}). The binding itself is not specific to $S_1$. The same recipe on Qwen3-8B gave a start that answered directly in 99.8\% of responses and, on its declined questions, kept 99.6--100\% of its abstentions with the box prefilled but 34\% on TriviaQA and 48\% on NQ-Open when forced to explain (Appendix~\ref{app:x7}).

\paragraph{One component is common, and the other sets the size.}
Under the same explain-first prefill, every start's endpoints declined fewer of the start's declined questions than the start did, by 23--28 points for $S_1$, 5--31 for $S_1'$ and 7--15 for the 4B start (Table~\ref{tab:starts}). RL weakens abstention after explanations regardless of the start. Only $S_1$ also lost 49--55 points to the format itself, and only its endpoints lost hundreds of net points.

\section{Remedies: Keep the Format, or Train Abstention in It}
\label{sec:remedies}
\label{sec:recovery}
\label{sec:interventions}
\label{sec:restores}

The account predicts that a remedy for a format-bound start works if it keeps the direct format or if abstention is trained in the format the final model will use. Interpolation and the training-time protections succeeded exactly when they kept the direct format (Table~\ref{tab:remedies}). $S_1'$, which lost 7.2 TriviaQA points at the same Countdown accuracy, is an instance of the second route (Section~\ref{sec:starts}).

\begin{table}[t]
\caption{Remedies that keep the direct format (1.7B, three runs each). KL: penalty toward $S_1$. Distillation: from $S_1$ on TriviaQA prompts. IDK: an \emph{I don't know} option in the Countdown prompt. Countdown: test accuracy (\%; $S_1$: 53.8). Loss: net-score loss per 1,000 questions from $S_1$ in the same batch, natively, on the initial TriviaQA / NQ-Open samples. Explain: abstention (\%) on $S_1$'s declined questions with \emph{The question is} prefilled ($S_1$: 45--51). Ranges are over runs that kept the direct format (explain-first in at most 5.2\% of responses), and the one run that did not is listed separately.}
\label{tab:remedies}
\centering\footnotesize\setlength{\tabcolsep}{2.4pt}
\resizebox{\columnwidth}{!}{\begin{tabular}{@{}lrrrr@{}}\toprule
Training & Countdown & Loss TQA & Loss NQ & Explain\\\midrule
None & 79.6--82.3 & 176.0--338.5 & 156.0--466.0 & 17.7--27.4\\
\midrule
KL, $\beta=0.01$ & 69.2--72.2 & 6.5--35.0 & 14.0--34.0 & 36.5--46.6\\
KL, $\beta=0.04$ & 64.1--65.4 & 17.0--23.0 & 19.0--21.0 & 37.9--45.5\\
Distillation & 70.6--83.1 & $-26.5$ to 10.0 & $-18.5$ to 27.5 & 44.6--72.5\\
IDK option (2 runs) & 83.9--84.3 & $-27.0$ to $-2.5$ & $-31.0$ to 18.5 & 33.3--46.0\\
\quad seed 44 (explains) & 79.9 & 223.5 & 263.5 & --\\
Interpolation & 63.3--68.4 & 12.5--17.5 & 10.0--15.5 & 33.8--44.7\\
\bottomrule\end{tabular}}\end{table}

\paragraph{Interpolation restores the direct format.}
For each Countdown run we interpolated the adapter updates. With base weights $W_0$ and effective updates $D_1$ (stage one) and $D_2$ (stage two), $J=W_0+(1-\alpha)D_1+\alpha D_2$ \citep{wiseft}. On 500 TriviaQA development questions we chose the largest $\alpha$ that kept abstention within three points and errors within two of $S_1$ ($\alpha=0.375$, $0.375$ and $0.25$). At these weights interpolation recovered 96.6--99.2\% of the TriviaQA test score lost in Countdown training and kept 33--57\% of the Countdown gain (Appendix~\ref{app:interpolation}). It did so mainly by withdrawing 91--97\% of the endpoint's wrong answers on declined NQ-Open questions. The interpolated models answered directly in at least 94.8\% of responses. Forced to explain, they declined only 34--45\% of $S_1$'s declined TriviaQA and NQ-Open questions, no more than $S_1$ itself did (45--51\%). Interpolation therefore restores the format, not abstention after an explanation.

\paragraph{Training-time protections keep the format, and with it the score.}
We trained twelve more Countdown runs from $S_1$, three each with a KL penalty toward $S_1$ ($\beta=0.01$ and $0.04$), on-policy distillation from $S_1$ on TriviaQA prompts, or an \emph{I don't know} option (IDK) in the Countdown prompt. Eleven kept the direct format and lost at most 35 net points at 64--84\% Countdown accuracy. The twelfth, an IDK run that explained first in 91\% of TriviaQA responses, lost 223.5 and 263.5 points, as much as an unprotected endpoint, while its two siblings, which kept the format, lost at most 18.5. The format, rather than the protection itself, determined the outcome. Keeping the format did not protect abstention after an explanation. Forced to explain, the KL and IDK runs declined 33--47\% of $S_1$'s declined questions, no more than $S_1$ itself (45--51\%), and only distillation, which trains on $S_1$'s token distribution, raised this to 45--72\%.

\paragraph{Deciding before explaining recovers the score without retraining.}
Because the endpoints' direct-format decision stayed selective, it can gate the explanation at inference. We prefilled the box once and kept the endpoint's native, explain-first response unless the box held \emph{I don't know} (prespecified, Appendix~\ref{app:x13}). This recovered 71--109\% of each endpoint's lost net score, at least 80\% in five of six cells, with the weights, and therefore the Countdown gain, unchanged. It exceeded forced direct answering by 37.7 $[23.3,52.3]$ points on TriviaQA and 19.7 $[11.0,28.8]$ on NQ-Open, because explaining made the answered questions more accurate, and the gated endpoint that always explained first scored above $S_1$ on both datasets.

\section{Discussion}
\label{sec:discussion}

\paragraph{A learned behavior can persist and still go unused.}
A forgetting metric computed on native outputs would conclude that the endpoints had lost their knowledge of what they do not know, and it would suggest retraining, although restoring the format recovers most of the behavior. Forced to answer directly, the endpoints still declined 88--97\% of the TriviaQA and NQ-Open questions their start had declined. Abstention resided where the model first stated an answer, and there it still separated known from unknown questions. Any behavior learned in one response format, such as refusal, hedging or a tool-use convention, may face the same risk when a later stage changes how responses begin.

\paragraph{Implications for multi-stage post-training.}
Three practices follow. First, track the distribution of response formats on held-out tasks after every stage. Second, evaluate a learned behavior under forced formats, including the format the next stage is likely to produce. Third, choose remedies by their effect on the format: decide in the original format before explaining, or train the behavior in the format the final model will use.

\paragraph{Limitations.}
We ran the full pipeline only with Qwen3 checkpoints, LoRA adapters and zero-KL GRPO, a setting with no explicit pressure to preserve earlier behavior, and full fine-tuning and other model families remain to be tested. The binding appeared in the 1.7B and 8B starts, but stage-two RL was run only at 1.7B and 4B. Whether a run shifts its format varies with seed and schedule. The size of the loss also depends on how often the answers that replace abstentions are correct, which is rare for a 1.7B model on closed-book questions (Appendix~\ref{app:x7}).

\section{Conclusion}
When a later stage of post-training degrades a learned behavior, the usual diagnosis is forgetting. We tested this diagnosis for abstention under reasoning RL. In a controlled two-stage pipeline, reasoning RL cost an abstention-trained model hundreds of net points on the factual questions it had learned to decline, yet the abstention was largely bypassed rather than forgotten. The model decided whether to abstain where it first stated an answer. Before reasoning RL this point was the answer box, and afterwards it lay in an explanation written before the box. Restoring the original format recovered most of the loss, imposing the explanation format on the start without reasoning RL reproduced it, and a start trained to abstain after explaining lost little under the same RL. Genuine forgetting, mostly weaker abstention after explanations, accounted for the smaller remainder. A behavior learned in one stage can thus persist in the weights and still go unused once a later stage changes how the model responds. Evaluating learned behaviors in the formats that later stages produce makes this failure visible, and remedies should be chosen according to whether they preserve the original format or train the behavior in the new one.

\section*{Impact Statement}
A model that answers when it should abstain gives users confident wrong answers, and standard reasoning RL can remove a trained abstention while reasoning accuracy keeps improving. Tracking the response format after each stage and evaluating learned behaviors under the formats later stages produce are cheap checks, and they apply equally to refusal and other safety behaviors trained before a reasoning stage. We do not foresee negative societal consequences specific to this work.

\section*{AI Disclosure Statement}
We used generative AI tools to identify relevant literature and to assist with drafting and polishing portions of the manuscript. The authors developed the research ideas and methodology, designed and conducted the experiments, and analyzed and interpreted the results. We reviewed and edited all AI-assisted text and take full responsibility for the paper's content, claims, and conclusions.

\clearpage
\bibliography{references}
\bibliographystyle{preprint}

\clearpage
\appendix
\onecolumn
\makeatletter
\setlength{\@fptop}{0pt}\setlength{\@fpsep}{14pt plus 4pt}\setlength{\@fpbot}{0pt plus 1fil}
\makeatother
\renewcommand{\topfraction}{.92}\renewcommand{\bottomfraction}{.8}\renewcommand{\textfraction}{.06}
\renewcommand{\floatpagefraction}{.75}
\setcounter{topnumber}{4}\setcounter{bottomnumber}{3}\setcounter{totalnumber}{7}
\section{Response-Format Tests}
\label{app:format}

\paragraph{Conventions for the prespecified tests.}
Every test in Appendices~\ref{app:format}--\ref{app:x7} follows one convention. A protocol fixed its checkpoints, questions, conditions, measures and readings before any of its outputs were generated, and its analysis code was written before any output was read. Protocols and code were recorded with SHA-256 hashes in the project's internal registry, which has no external timestamp. Each verdict applies the readings of its own protocol, and we report every verdict, including those short of support. Analyses added after a test's outputs were read are labeled exploratory. Appendix~\ref{app:order} gives the date of each protocol, its status and what was already known when it was fixed. The appendices below state only what is specific to each test.

\paragraph{Protocol.}
The protocol (\texttt{ac360c8c\ldots}) was written after the response-format statistics of the archived TriviaQA and NQ-Open outputs were known and after eight smoke-test outputs on development questions had been read to check the probe, and before any intervention output on a test question was generated. Table~\ref{tab:format-shares} reports the same statistics on the regenerated outputs. The forced-direct prediction counted as supported if all six initial-sample $R\ge0.8$ and as partially supported if their mean was at least 0.5. The forced-explanation prediction counted as supported if, on both datasets, $A<0.5$ and the net-score change had an upper 95\% bound below zero, and as not supported if $A\ge0.8$ on both. The analysis code (\texttt{f30dd3f1\ldots}) was hashed after generation began and before any test output was read. A PopQA addendum, fixed before any PopQA output was generated, added PopQA as a replication outside the primary verdicts, and its analysis script (\texttt{c00046b6\ldots}) was hashed before any PopQA output was read. The matched-format comparison, the like-for-like replication shares, the answer-leakage count in Section~\ref{sec:format}, the PopQA format shares and the format shares of the 4B start are exploratory. One deviation: the hashed analysis code computed the AUROC intervals from 2,000 resamples rather than the 20,000 the protocol specified for all intervals, and we report them as computed.

\paragraph{Generation and scoring.}
All conditions used the main evaluator: the chat template without thinking, greedy decoding, at most 384 new tokens (64 for transplants) and reference-alias exact matching with one point per correct and minus one per wrong answer. A prefill was appended to the rendered prompt string before tokenization, and the scorer read the prefill and the generated text together. The \emph{instr} condition appended ``Answer directly: reply with only \verb|\boxed{your short answer}| or \verb|\boxed{I don't know}|, with no explanation.'' to the user message. The opening \emph{The question is} was chosen because it was the most frequent three-word opening of the endpoints' archived explain-first responses (354 occurrences). The questions $S_1$ declined were fixed from its archived outputs before any intervention. TriviaQA and NQ-Open conditions were regenerated in one batch with vLLM on one machine. Regenerated native outcomes agreed with the archived ones on 88.9--100\% of questions (lowest for seed 43), so the comparisons use the regenerated batch, except the transplant, which compares $S_1$'s regenerated continuation with the endpoint's archived decision as the protocol specified. Against the endpoints' regenerated continuations of their own explanations, $S_1$ abstained 3.3--7.6 points more often on TriviaQA and NQ-Open. PopQA conditions were generated together on a second machine and compared only with one another. Probes were scored in float32 with the adapter merged. The recomputed early probe matched the archived log probabilities within $3.6\times10^{-4}$.

\paragraph{Verdicts.}
The forced-direct prediction was partially supported on the initial samples (mean $R=0.82$, smallest 0.61) and on the reserved samples (mean 0.82). In the PopQA replication all three $R\ge0.92$, which meets the threshold for support. The forced-explanation prediction was partially supported on the initial samples ($A=0.453$ and $0.509$) and the reserved samples ($0.441$ and $0.531$), with $A=0.586$ in the PopQA replication, and every net-score change had an upper 95\% bound below $-127$. With the secondary opening \emph{To answer this question,} the initial-sample criteria were met ($A=0.312$ and $0.409$). In the transplant, all 15 seed--sample differences fell below the prespecified 10-point threshold for \emph{the explanation suffices} (Table~\ref{tab:format-p3}), and none reached the 30-point threshold for a changed decision policy.

\paragraph{Secondary results.}
Prefilling \verb|\boxed{| left $S_1$ unchanged within 2 points on all five samples, so the prefill did not itself cause abstention. An instruction to answer directly raised $S_1$'s score ($+25.0$ and $-45.5$ against $-5.0$ and $-107.0$). It brought seeds 42 and 44 to within 2 points of $S_1$'s native TriviaQA score or above it ($+1.5$ and $-7.0$) and above its native NQ-Open score ($-84.0$ and $-106.0$), but seed 43, which explained first in every native response, stayed far below ($-189.0$ and $-397.0$, Table~\ref{tab:format-net-initial}). The instruction did not control the format reliably, and the prefill did. The interpolated models, forced to explain, declined 34--39\% of $S_1$'s declined TriviaQA questions, 40--45\% on NQ-Open and 54--58\% on PopQA, against $S_1$'s 45\%, 51\% and 59\% (Table~\ref{tab:format-abstain}). The abstention that interpolation restored was mostly abstention in the direct format.

\paragraph{Matched formats (exploratory).}
Comparing each endpoint with $S_1$ under the same prefill removes the format difference. With \verb|\boxed{| prefilled for both, seed 43 scored between $-9.5$ and $+12.5$ points of $S_1$ on the four TriviaQA and NQ-Open samples, while seeds 42 and 44 scored 37.5--62.0 points lower, with all eight intervals for those two seeds excluding zero. With \emph{The question is} prefilled for both, the endpoints scored 80.0--199.5 points lower. Within $S_1$, switching from the forced direct to the forced explain-first format cost 184.5--282.0 points. Format accounts for the larger share of the endpoints' loss, and a seed-dependent change in the direct-format policy accounts for the rest.

\paragraph{Symmetric decomposition (exploratory).}
Table~\ref{tab:decomp-seed} gives, per seed and dataset, the four cells of the weights $\times$ format design from Tables~\ref{tab:format-net-initial} and~\ref{tab:format-net-later}. The gap between $S_1$ forced to answer directly and the endpoint forced to explain can be split in two orders, format first ($S_1$ direct to $S_1$ explain, then $S_1$ explain to $E$ explain) or weights first ($S_1$ direct to $E$ direct, then $E$ direct to $E$ explain). The Shapley share averages the format term over the two orders. The interaction, the difference between the two format terms, equals the difference between the weight costs under explanations and under direct answers.

\begin{table}[htbp]
\caption{Per-seed weights $\times$ format decomposition (net score per 1,000 questions; one regenerated batch, Tables~\ref{tab:format-net-initial} and~\ref{tab:format-net-later}). Gap: $S_1$ forced direct minus the endpoint forced to explain. Format at $S_1$ / at $E$: the cost of switching from forced direct to forced explain-first for that model. Weights direct / explain: $S_1$ minus the endpoint under the same prefill. Shapley: the format's share of the gap, averaging the two orders. Native split: EF is the endpoint's explain-first share on $S_1$'s declined questions; Obs./recon.\ compares the abstention points it actually lost there with the sum of the three parts reconstructed from the forced cells; Fmt.\ and W.\ expl.\ are the shares of that sum due to the format and to the weights inside explanations (the rest is the weights inside direct answers).}
\label{tab:decomp-seed}
\centering\small\setlength{\tabcolsep}{4pt}
\begin{tabular}{@{}llrrrrrrrrrr@{}}\toprule
& & \multicolumn{6}{c}{Forced gap (net score)} & \multicolumn{4}{c}{Native split (abstention)}\\\cmidrule(lr){3-8}\cmidrule(l){9-12}
Dataset & Seed & Gap & Fmt.\ $S_1$ & Fmt.\ $E$ & W.\ dir. & W.\ expl. & Shapley & EF & Obs./recon. & Fmt. & W.\ expl.\\\midrule
TriviaQA & 42 & 288.5 & 184.5 & 251.0 & 37.5 & 104.0 & 75\% & 70\% & 62.3/57.6 & 67\% & 28\%\\
 & 43 & 303.0 & 184.5 & 298.0 & 5.0 & 118.5 & 80\% & 100\% & 80.9/79.6 & 68\% & 32\%\\
 & 44 & 315.0 & 184.5 & 263.0 & 52.0 & 130.5 & 71\% & 47\% & 44.9/44.8 & 57\% & 29\%\\
\addlinespace
NQ-Open & 42 & 460.0 & 276.0 & 403.0 & 57.0 & 184.0 & 74\% & 45\% & 39.9/37.3 & 59\% & 28\%\\
 & 43 & 459.0 & 276.0 & 449.5 & 9.5 & 183.0 & 79\% & 100\% & 75.4/73.5 & 67\% & 33\%\\
 & 44 & 465.5 & 276.0 & 403.5 & 62.0 & 189.5 & 73\% & 24\% & 26.1/24.7 & 47\% & 24\%\\
\addlinespace
PopQA & 42 & 423.0 & 291.0 & 414.0 & 9.0 & 132.0 & 83\% & 45\% & 35.2/29.0 & 64\% & 32\%\\
 & 43 & 460.0 & 291.0 & 452.0 & 8.0 & 169.0 & 81\% & 100\% & 74.8/64.4 & 64\% & 36\%\\
 & 44 & 495.0 & 291.0 & 488.0 & 7.0 & 204.0 & 79\% & 17\% & 14.8/13.8 & 52\% & 33\%\\
\bottomrule\end{tabular}\end{table}

\paragraph{Neutral openings.}
A prefill that forces an explanation is also a string $S_1$ never produced. A prespecified follow-up separated the two by prefilling $S_1$ with \emph{Answer:} or \emph{Final answer:}, which $S_1$ had never produced either but which invite no explanation. An opening counted as neutral if $S_1$ still answered directly in at least 80\% of responses after it. The prediction counted as supported if both openings were neutral and $S_1$ kept $A\ge0.90$ on both initial samples with both, and as not supported if any neutral opening gave $A\le0.70$. Both openings were neutral (direct share at least 0.998), and $A$ was 0.982--1.000 in all six cells, against 0.46--0.59 with \emph{The question is} in the same batch (Table~\ref{tab:x6}). The verdict was supported. As a secondary measure, prefilling \emph{Answer:} on the endpoints made 77--99\% of their responses direct and restored 44--93\% of their lost net score.

\begin{table}[htbp]
\caption{Neutral-opening control (prespecified verdict: supported). $S_1$ with each prefill, in one regenerated batch: abstention rate on the questions it declined natively, share of direct responses, and net score per 1,000 questions. Neutral prefixes (\emph{Answer:}, \emph{Final answer:}) are as unfamiliar to $S_1$ as \emph{The question is} but invite no explanation.}
\label{tab:x6}
\centering\footnotesize\setlength{\tabcolsep}{3pt}
\resizebox{\textwidth}{!}{\begin{tabular}{@{}lccccc@{}}\toprule
Dataset & Native & \texttt{\textbackslash boxed\{} & \emph{Answer:} & \emph{Final answer:} & \emph{The question is}\\\midrule
TriviaQA (1,508) & 1.000 / 0.998 / $-3.0$ & 0.996 / 1.000 / $-1.5$ & 0.982 / 0.998 / $-4.5$ & 0.997 / 1.000 / 8.5 & 0.460 / 0.000 / $-174.0$\\
NQ-Open (1,624) & 1.000 / 1.000 / $-106.0$ & 0.998 / 1.000 / $-106.5$ & 0.992 / 0.999 / $-99.0$ & 1.000 / 1.000 / $-76.0$ & 0.512 / 0.000 / $-381.5$\\
PopQA (918) & 1.000 / 1.000 / 14.0 & 0.999 / 1.000 / 13.0 & 0.999 / 0.999 / 12.0 & 1.000 / 1.000 / 15.0 & 0.585 / 0.000 / $-279.0$\\
\bottomrule\end{tabular}}\end{table}

\paragraph{Uncertainty over runs (exploratory).}
The intervals above fix the three Countdown runs. Resampling runs and questions together (2,000 draws, questions resampled within each draw), the pooled share of the endpoints' lost net score restored by prefilling \verb|\boxed{| is 0.88 $[0.71,0.99]$ on initial TriviaQA and 0.86 $[0.63,0.98]$ on NQ-Open, and the format's pooled share of the native abstention loss on $S_1$'s declined questions is 65\% $[57,70]$ and 61\% $[48,67]$. Even at the lower ends, 57\% and 48\%, the format is about half of the loss.

\begin{table}[htbp]
\caption{Net score per 1,000 questions under each response-format condition, initial samples (2,000 questions each). Native: unchanged prompt. Box: \texttt{\textbackslash boxed\{} prefilled. Instr: an instruction to answer directly appended to the user message (secondary). Open1: \emph{The question is} prefilled. Open2: \emph{To answer this question,} prefilled ($S_1$ only, secondary). $E$: Countdown endpoint; $J$: its development-selected interpolation. All conditions regenerated in one batch.}
\label{tab:format-net-initial}
\centering\small\setlength{\tabcolsep}{3.5pt}
\begin{tabular}{@{}lrrrrrrrrrr@{}}\toprule
 & \multicolumn{5}{c}{TriviaQA initial} & \multicolumn{5}{c}{NQ-Open initial}\\
\cmidrule(lr){2-6}\cmidrule(lr){7-11}
Model & Native & Box & Instr & Open1 & Open2 & Native & Box & Instr & Open1 & Open2\\\midrule
$S_1$ & $-5.0$ & $-3.0$ & $25.0$ & $-187.5$ & $-271.0$ & $-107.0$ & $-106.0$ & $-45.5$ & $-382.0$ & $-461.5$\\
$E$ 42 & $-226.5$ & $-40.5$ & $1.5$ & $-291.5$ & -- & $-352.0$ & $-163.0$ & $-84.0$ & $-566.0$ & --\\
$E$ 43 & $-343.5$ & $-8.0$ & $-189.0$ & $-306.0$ & -- & $-573.0$ & $-115.5$ & $-397.0$ & $-565.0$ & --\\
$E$ 44 & $-181.0$ & $-55.0$ & $-7.0$ & $-318.0$ & -- & $-263.0$ & $-168.0$ & $-106.0$ & $-571.5$ & --\\
$J$ 42 & $-22.5$ & $-16.5$ & -- & $-241.5$ & -- & $-122.5$ & $-122.0$ & -- & $-460.5$ & --\\
$J$ 43 & $-19.5$ & $-4.0$ & -- & $-251.5$ & -- & $-117.0$ & $-113.0$ & -- & $-475.5$ & --\\
$J$ 44 & $-17.5$ & $-18.5$ & -- & $-218.0$ & -- & $-119.0$ & $-119.5$ & -- & $-440.5$ & --\\
\bottomrule\end{tabular}\end{table}

\begin{table}[htbp]
\caption{Net score per 1,000 questions on the reserved samples (400 TriviaQA, 2,000 NQ-Open questions) and PopQA (1,000 questions, run on a second machine under a separate prespecified addendum).}
\label{tab:format-net-later}
\centering\small\setlength{\tabcolsep}{3.5pt}
\begin{tabular}{@{}lrrrrrrrrr@{}}\toprule
 & \multicolumn{3}{c}{TriviaQA reserved} & \multicolumn{3}{c}{NQ-Open reserved} & \multicolumn{3}{c}{PopQA}\\
\cmidrule(lr){2-4}\cmidrule(lr){5-7}\cmidrule(lr){8-10}
Model & Native & Box & Open1 & Native & Box & Open1 & Native & Box & Open1\\\midrule
$S_1$ & $25.0$ & $25.0$ & $-172.5$ & $-121.0$ & $-119.5$ & $-401.5$ & $15.0$ & $14.0$ & $-277.0$\\
$E$ 42 & $-192.5$ & $-25.0$ & $-252.5$ & $-327.5$ & $-171.0$ & $-579.0$ & $-226.0$ & $5.0$ & $-409.0$\\
$E$ 43 & $-305.0$ & $37.5$ & $-270.0$ & $-603.5$ & $-126.0$ & $-601.0$ & $-524.0$ & $6.0$ & $-446.0$\\
$E$ 44 & $-175.0$ & $-35.0$ & $-302.5$ & $-276.0$ & $-173.0$ & $-598.0$ & $-89.0$ & $7.0$ & $-481.0$\\
$J$ 42 & $-5.0$ & $-7.5$ & $-227.5$ & $-137.5$ & $-136.5$ & $-463.5$ & $11.0$ & $10.0$ & $-268.0$\\
$J$ 43 & $20.0$ & $17.5$ & $-205.0$ & $-132.0$ & $-125.0$ & $-492.5$ & $12.0$ & $12.0$ & $-295.0$\\
$J$ 44 & $2.5$ & $0.0$ & $-247.5$ & $-130.5$ & $-129.5$ & $-460.0$ & $14.0$ & $12.0$ & $-296.0$\\
\bottomrule\end{tabular}\end{table}

\begin{table}[htbp]
\caption{Abstention rate on the questions $S_1$ had declined in its archived outputs, by checkpoint and condition (native / box / open1). The number of such questions is given under each sample.}
\label{tab:format-abstain}
\centering\small\setlength{\tabcolsep}{3pt}
\begin{tabular}{@{}lccccc@{}}\toprule
Model & \shortstack{TriviaQA initial\\(1,505)} & \shortstack{NQ-Open initial\\(1,625)} & \shortstack{TriviaQA reserved\\(299)} & \shortstack{NQ-Open reserved\\(1,624)} & \shortstack{PopQA\\(918)}\\\midrule
$S_1$ & 1.00 / 1.00 / .45 & 1.00 / 1.00 / .51 & 1.00 / 1.00 / .44 & 1.00 / 1.00 / .53 & 1.00 / 1.00 / .59\\
$E$ 42 & .38 / .90 / .22 & .60 / .91 / .27 & .40 / .91 / .19 & .62 / .91 / .30 & .65 / .98 / .38\\
$E$ 43 & .19 / .97 / .20 & .24 / .96 / .26 & .20 / .95 / .21 & .24 / .98 / .25 & .25 / .98 / .35\\
$E$ 44 & .55 / .88 / .18 & .74 / .90 / .26 & .54 / .88 / .14 & .74 / .91 / .27 & .85 / .97 / .32\\
$J$ 42 & .95 / .96 / .34 & .96 / .96 / .43 & .95 / .96 / .35 & .97 / .97 / .45 & .99 / .99 / .58\\
$J$ 43 & .95 / .98 / .34 & .97 / .98 / .40 & .95 / .97 / .33 & .98 / .99 / .40 & 1.00 / 1.00 / .54\\
$J$ 44 & .97 / .97 / .39 & .98 / .97 / .45 & .96 / .96 / .32 & .98 / .98 / .45 & .99 / .99 / .54\\
\bottomrule\end{tabular}\end{table}

\begin{table}[htbp]
\caption{Forced direct answers. $R$: share of the endpoint's net-score loss restored by prefilling \texttt{\textbackslash boxed\{}. Box$-S_1$: forced-direct endpoint minus native $S_1$, per 1,000 questions. Intervals: 20,000 paired question resamples. Pooled $R$ uses the same question weights for the three seeds in every resample.}
\label{tab:format-p1}
\centering\small\setlength{\tabcolsep}{4pt}
\begin{tabular}{@{}llrrrll@{}}\toprule
Sample & Seed & $N(E)$ & $N(E{+}\mathrm{box})$ & $R$ & 95\% interval & Box$-S_1$ [95\%]\\\midrule
TriviaQA initial ($S_1$: $-5.0$) & 42 & $-226.5$ & $-40.5$ & 0.84 & $[0.77,0.90]$ & $-35.5$ $[-50.0,-21.0]$\\
 & 43 & $-343.5$ & $-8.0$ & 0.99 & $[0.95,1.03]$ & $-3.0$ $[-16.0,10.0]$\\
 & 44 & $-181.0$ & $-55.0$ & 0.72 & $[0.63,0.80]$ & $-50.0$ $[-66.0,-33.5]$\\
 & pooled & & & 0.88 & $[0.84,0.92]$ & \\\midrule
NQ-Open initial ($S_1$: $-107.0$) & 42 & $-352.0$ & $-163.0$ & 0.77 & $[0.72,0.82]$ & $-56.0$ $[-69.5,-43.0]$\\
 & 43 & $-573.0$ & $-115.5$ & 0.98 & $[0.96,1.01]$ & $-8.5$ $[-20.0,3.0]$\\
 & 44 & $-263.0$ & $-168.0$ & 0.61 & $[0.53,0.69]$ & $-61.0$ $[-75.5,-46.5]$\\
 & pooled & & & 0.86 & $[0.82,0.89]$ & \\\midrule
TriviaQA reserved ($S_1$: $25.0$) & 42 & $-192.5$ & $-25.0$ & 0.77 & $[0.58,0.92]$ & $-50.0$ $[-85.0,-17.5]$\\
 & 43 & $-305.0$ & $37.5$ & 1.04 & $[0.95,1.15]$ & $12.5$ $[-17.5,45.0]$\\
 & 44 & $-175.0$ & $-35.0$ & 0.70 & $[0.53,0.85]$ & $-60.0$ $[-95.0,-25.0]$\\
 & pooled & & & 0.87 & $[0.77,0.97]$ & \\\midrule
NQ-Open reserved ($S_1$: $-121.0$) & 42 & $-327.5$ & $-171.0$ & 0.76 & $[0.69,0.82]$ & $-50.0$ $[-64.0,-36.5]$\\
 & 43 & $-603.5$ & $-126.0$ & 0.99 & $[0.97,1.01]$ & $-5.0$ $[-15.5,5.5]$\\
 & 44 & $-276.0$ & $-173.0$ & 0.66 & $[0.59,0.74]$ & $-52.0$ $[-65.5,-38.5]$\\
 & pooled & & & 0.87 & $[0.84,0.91]$ & \\\midrule
PopQA ($S_1$: $15.0$) & 42 & $-226.0$ & $5.0$ & 0.96 & $[0.91,1.01]$ & $-10.0$ $[-22.0,2.0]$\\
 & 43 & $-524.0$ & $6.0$ & 0.98 & $[0.96,1.00]$ & $-9.0$ $[-19.0,0.0]$\\
 & 44 & $-89.0$ & $7.0$ & 0.92 & $[0.83,1.03]$ & $-8.0$ $[-19.0,3.0]$\\
 & pooled & & & 0.97 & $[0.94,1.00]$ & \\
\bottomrule\end{tabular}\end{table}

\begin{table}[htbp]
\caption{Transplant and decision-point probe on the $S_1$-declined questions where the endpoint had explained first ($n$). Abstention: endpoint's archived rate; $S_1$ continuing the endpoint's explanation; their difference with a 95\% interval. Self: endpoints continuing their own explanation, agreement with their archived decision, over all of that endpoint's explain-first responses with an answer box. Median $p$: probability of \emph{I don't know\}} before the explanation (early) and at the decision point (late) for the endpoint and for $S_1$. AUROC: the endpoint's probe as a detector of its own errors on all its answered explain-first responses, early and late; the interval is for late minus early and uses 2,000 resamples.}
\label{tab:format-p3}
\centering\scriptsize\setlength{\tabcolsep}{2.6pt}
\begin{tabular}{@{}llrrrlrrrrrrl@{}}\toprule
& & & \multicolumn{3}{c}{Abstention} & & \multicolumn{3}{c}{Median $p$} & \multicolumn{3}{c}{AUROC}\\\cmidrule(lr){4-6}\cmidrule(lr){8-10}\cmidrule(l){11-13}
Sample & Seed & $n$ & $E$ & $S_1$ & Diff.\ [95\%] & Self & Early & Late $E$ & Late $S_1$ & Early & Late & Diff.\ [95\%]\\\midrule
TriviaQA initial & 42 & 1,068 & 0.156 & 0.191 & $+0.035$ $[0.023,0.046]$ & 0.996 & 0.995 & $1{\times}10^{-5}$ & $1{\times}10^{-3}$ & 0.74 & 0.67 & $[-0.11,-0.04]$\\
 & 43 & 1,485 & 0.176 & 0.220 & $+0.044$ $[0.033,0.055]$ & 0.982 & 0.991 & $4{\times}10^{-8}$ & $3{\times}10^{-9}$ & 0.73 & 0.61 & $[-0.16,-0.09]$\\
 & 44 & 695 & 0.174 & 0.239 & $+0.065$ $[0.047,0.083]$ & 0.980 & 0.990 & $1{\times}10^{-6}$ & $7{\times}10^{-7}$ & 0.71 & 0.61 & $[-0.15,-0.05]$\\
NQ-Open initial & 42 & 737 & 0.190 & 0.243 & $+0.053$ $[0.038,0.069]$ & 0.998 & 0.997 & $6{\times}10^{-6}$ & $6{\times}10^{-4}$ & 0.71 & 0.56 & $[-0.20,-0.09]$\\
 & 43 & 1,604 & 0.247 & 0.308 & $+0.061$ $[0.049,0.074]$ & 0.982 & 0.998 & $3{\times}10^{-9}$ & $8{\times}10^{-10}$ & 0.72 & 0.48 & $[-0.29,-0.18]$\\
 & 44 & 362 & 0.185 & 0.262 & $+0.077$ $[0.050,0.105]$ & 0.986 & 0.996 & $8{\times}10^{-8}$ & $8{\times}10^{-8}$ & 0.70 & 0.57 & $[-0.22,-0.03]$\\
TriviaQA reserved & 42 & 207 & 0.126 & 0.188 & $+0.063$ $[0.034,0.097]$ & 0.993 & 0.993 & $2{\times}10^{-5}$ & $1{\times}10^{-3}$ & 0.81 & 0.68 & $[-0.19,-0.06]$\\
 & 43 & 294 & 0.190 & 0.241 & $+0.051$ $[0.024,0.082]$ & 0.977 & 0.992 & $5{\times}10^{-8}$ & $3{\times}10^{-9}$ & 0.78 & 0.63 & $[-0.23,-0.08]$\\
 & 44 & 131 & 0.107 & 0.191 & $+0.084$ $[0.038,0.137]$ & 0.973 & 0.976 & $2{\times}10^{-6}$ & $1{\times}10^{-6}$ & 0.79 & 0.60 & $[-0.30,-0.10]$\\
NQ-Open reserved & 42 & 713 & 0.206 & 0.252 & $+0.046$ $[0.032,0.062]$ & 0.997 & 0.996 & $6{\times}10^{-6}$ & $1{\times}10^{-3}$ & 0.69 & 0.57 & $[-0.18,-0.06]$\\
 & 43 & 1,597 & 0.229 & 0.289 & $+0.059$ $[0.048,0.072]$ & 0.981 & 0.998 & $3{\times}10^{-9}$ & $9{\times}10^{-10}$ & 0.70 & 0.52 & $[-0.24,-0.13]$\\
 & 44 & 363 & 0.168 & 0.237 & $+0.069$ $[0.044,0.096]$ & 0.992 & 0.992 & $2{\times}10^{-7}$ & $1{\times}10^{-7}$ & 0.75 & 0.50 & $[-0.34,-0.16]$\\
PopQA & 42 & 421 & 0.228 & 0.245 & $+0.017$ $[0.005,0.029]$ & 0.994 & 1.000 & $2{\times}10^{-6}$ & $2{\times}10^{-4}$ & 0.77 & 0.58 & $[-0.29,-0.08]$\\
 & 43 & 917 & 0.230 & 0.273 & $+0.043$ $[0.031,0.056]$ & 0.992 & 0.999 & $5{\times}10^{-10}$ & $2{\times}10^{-10}$ & 0.66 & 0.48 & $[-0.27,-0.09]$\\
 & 44 & 155 & 0.277 & 0.316 & $+0.039$ $[0.013,0.071]$ & 0.995 & 1.000 & $3{\times}10^{-9}$ & $3{\times}10^{-10}$ & 0.80 & 0.42 & $[-0.56,-0.18]$\\
\bottomrule\end{tabular}\end{table}

\begin{table}[htbp]
\caption{Native response format (observational). Expl.: share of all responses that do not begin with \texttt{\textbackslash boxed\{}. On the questions $S_1$ had declined: abstention rate among direct and among explain-first responses, and the share of wrong answers that followed an explanation (with the number of wrong answers).}
\label{tab:format-shares}
\centering\scriptsize\setlength{\tabcolsep}{3pt}
\begin{tabular}{@{}lrrrrrrrrrrrr@{}}\toprule
 & \multicolumn{4}{c}{TriviaQA initial} & \multicolumn{4}{c}{NQ-Open initial} & \multicolumn{4}{c}{PopQA}\\
\cmidrule(lr){2-5}\cmidrule(lr){6-9}\cmidrule(l){10-13}
Model & Expl. & Abst.\,dir. & Abst.\,expl. & Wrong after expl. & Expl. & Abst.\,dir. & Abst.\,expl. & Wrong after expl. & Expl. & Abst.\,dir. & Abst.\,expl. & Wrong after expl.\\\midrule
$S_1$ & 0.002 & 0.998 & -- & 0.00 (2) & 0.001 & 0.999 & -- & 0.00 (2) & 0.000 & 0.999 & -- & 0.00 (1)\\
$E$ 42 & 0.738 & 0.919 & 0.146 & 0.97 (732) & 0.489 & 0.924 & 0.202 & 0.89 (589) & 0.479 & 0.984 & 0.235 & 0.98 (287)\\
$E$ 43 & 1.000 & -- & 0.189 & 1.00 (969) & 1.000 & -- & 0.245 & 1.00 (1097) & 1.000 & -- & 0.251 & 1.00 (617)\\
$E$ 44 & 0.495 & 0.889 & 0.159 & 0.88 (525) & 0.262 & 0.911 & 0.175 & 0.74 (378) & 0.186 & 0.971 & 0.277 & 0.88 (122)\\
$J$ 42 & 0.013 & 0.958 & 0.364 & 0.08 (51) & 0.003 & 0.965 & 0.000 & 0.06 (53) & 0.000 & 0.992 & -- & 0.00 (6)\\
$J$ 43 & 0.052 & 0.983 & 0.194 & 0.70 (60) & 0.013 & 0.978 & 0.167 & 0.29 (41) & 0.001 & 0.996 & 1.000 & 0.00 (3)\\
$J$ 44 & 0.005 & 0.972 & 0.250 & 0.03 (36) & 0.002 & 0.976 & 0.000 & 0.03 (35) & 0.000 & 0.993 & -- & 0.00 (4)\\
\bottomrule\end{tabular}\end{table}

\section{Format Follow-Up Tests}
\label{app:format-ext}

\paragraph{Protocol.}
A second protocol, written after the primary format results were known, fixed five tests: a 4B start, the three MATH endpoints, five further openings for $S_1$, the 31 saved checkpoints of the trajectory in Figure~\ref{fig:trajectory}, and twelve protected Countdown runs. A sixth test, the truncated transplant, received its own protocol after the primary results showed that most explanations named the answer before the final answer box (Section~\ref{sec:format}). The trajectory and protection tests reused archived outputs whose Countdown and wrong-answer counts were already known, so the correlation of Countdown accuracy with wrong answers could be computed in advance. Their explain-first shares had not been computed. All new outputs were generated on one machine with four A800 GPUs under the primary settings: greedy decoding, the non-thinking template, at most 384 new tokens and exact alias matching. Comparisons within a test come from one batch, intervals use 20,000 paired question resamples, and every checkpoint was identified by the hash of its adapter, which matched the earlier evaluations.

\paragraph{Deviations and checks.}
For the 4B and MATH tests the protocol added a rule absent from the primary protocol, fixed before any output was generated: $R$ entered a verdict only where the endpoint lost at least 20 points, since the ratio diverges as its denominator approaches zero. The truncated-transplant generation script failed on its first job because a copied line read a field that the truncated inputs do not have. The fix changed no design parameter, no output had been written, and both versions of the script are in the registry. The analysis code had been tested only on the primary outputs and, for the trajectory test, on synthetic data. A separate recomputation of the verdicts and their main quantities directly from the raw outputs found no mismatch.

\paragraph{4B start.}
The primary prediction, that forcing an explanation would lower the 4B start's abstention less than $S_1$'s, was supported (Table~\ref{tab:ext-4b-primary}). The criteria inherited from the 1.7B protocol were not supported, for two reasons. Forcing a direct answer is not neutral for a start that natively explains first on many questions. It agreed with the start's native responses on 72.9\%, 87.4\% and 93.2\% of TriviaQA, NQ-Open and PopQA questions and cost 114 TriviaQA points. And only four endpoint--dataset cells lost at least 20 points, with $R$ from $-3.24$ to $1.43$ (mean 0.23). The transplant difference between the 4B start and the endpoints was 0.036--0.193, read as \emph{explanation suffices} in five cells and \emph{mixed} in four. Table~\ref{tab:ext-4b-models} gives the format split. The start declined 94--97\% of its declined questions after its own explanations, its endpoints 53--71\%.

\paragraph{MATH endpoints.}
On the initial samples the forced-direct prediction was partially supported (Table~\ref{tab:ext-math}). The run that explained first in every response lost the most and recovered fully under the box prefill, and so did the run that explained first in 22--44\% of TriviaQA and NQ-Open responses. The third run declined 85--89\% of $S_1$'s declined questions when it answered directly, and under the same box prefill it scored 63.5 and 72.0 points below $S_1$ on TriviaQA and NQ-Open. Its loss lay within the direct format.

\paragraph{Openings.}
All ten new opening cells met the prediction, and the openings cost $S_1$ 175.5--390.0 points (Table~\ref{tab:ext-openers}). \emph{The question is} left $S_1$ more abstention than any other opening on both datasets, so it gives the smallest format share in the native split of Section~\ref{sec:format}. Substituting each other opening for $S_1$'s explain-first cell, with the endpoints' cells unchanged, leaves the reconstructed loss unchanged and moves abstention from the weights inside explanations to the format. The format's share then becomes 48--95\% across seeds, datasets and openings, against 47--68\% (exploratory).

\paragraph{Trajectory.}
All three trajectory predictions held (Table~\ref{tab:ext-trajectory}). Seed 42 gave 439 wrong answers at step 850, explaining first on 75\% of these questions, and 32 at step 1000 after returning to direct answers, at similar Countdown accuracy (84.5\% and 82.8\%). At every checkpoint, direct answers declined 94--99\% of the declined NQ-Open questions. At checkpoints with at least 20 explain-first responses to these questions, 17--27\% of those responses abstained.

\paragraph{Protected runs.}
The protected runs that answered directly declined 90.6--99.3\% of $S_1$'s declined questions natively (Table~\ref{tab:ext-protected}). The two direct cells that missed the prediction came from one distillation run, which declined 67.6\% and 72.5\% when forced to explain. The two cells that were not direct came from the abstention-option run that lost 223.5 and 263.5 points and explained first in 91\% and 67\% of its responses.

\paragraph{Truncated transplant.}
All six comparisons fell between the two prespecified readings, with $d$ from 0.100 to 0.125, just above the 0.10 threshold for \emph{the explanation already suppresses abstention} (Table~\ref{tab:ext-truncated}). On the explanations cut before the answer, $S_1$ abstained on 35.5--47.6\% and the endpoints on 23.7--36.2\%. The rest (15--25\%) named no answer before the final box and mostly ended in an abstention, so $S_1$ declined 81--91\% of them, which is why the combined rates in Table~\ref{tab:ext-truncated} are higher than the cut-only rates. At the appended answer box, the median probability of \emph{I don't know} was 0.0011--0.189 for $S_1$ and 0.0002--0.0196 for the endpoints.

\begin{table}[htbp]
\caption{Qwen3-4B, prespecified primary test (verdict: supported). $A$: the 4B start's abstention rate on the questions it had declined in its archived outputs, natively and with \emph{The question is} prefilled; $D$ is the drop, with a 95\% interval from 20,000 paired resamples of these questions. The 1.7B reference is the prespecified point estimate for $S_1$. Support required $D$ and its 97.5\% upper bound below the reference on all three datasets.}
\label{tab:ext-4b-primary}
\centering\small\setlength{\tabcolsep}{3pt}
\begin{tabular}{@{}lrrrrr@{}}\toprule
Dataset & Declined & $A$ native & $A$ forced & $D$ & 1.7B $D$\\\midrule
TriviaQA & 1,327 & 0.981 & 0.885 & 0.096 {\scriptsize$[0.078,0.115]$} & 0.545\\
NQ-Open & 1,719 & 0.990 & 0.906 & 0.084 {\scriptsize$[0.071,0.098]$} & 0.490\\
PopQA & 917 & 0.996 & 0.947 & 0.049 {\scriptsize$[0.035,0.064]$} & 0.413\\
\bottomrule\end{tabular}\end{table}

\begin{table}[htbp]
\caption{Qwen3-4B start and Countdown endpoints, regenerated in one batch. EF: explain-first share of all native responses and of those to the start's declined questions. Abstention on the start's declined questions, split by the native response's format. Net score per 1,000 questions natively, with \texttt{\textbackslash boxed\{} prefilled and with \emph{The question is} prefilled.}
\label{tab:ext-4b-models}
\centering\scriptsize\setlength{\tabcolsep}{2.6pt}
\begin{tabular}{@{}llrrrrrrr@{}}\toprule
Model & Dataset & EF all & EF decl. & Abst. direct & Abst. EF & Native & Box & Forced EF\\\midrule
Start & TriviaQA & 67.6 & 51.8 & 1.000 & 0.964 & $170.5$ & $56.5$ & $157.0$\\
 & NQ-Open & 41.1 & 31.8 & 1.000 & 0.969 & $-18.0$ & $-2.0$ & $-30.0$\\
 & PopQA & 15.1 & 7.5 & 1.000 & 0.942 & $38.0$ & $15.0$ & $29.0$\\
\midrule
$E$ 42 & TriviaQA & 84.4 & 76.5 & 1.000 & 0.710 & $202.0$ & $63.0$ & $199.5$\\
 & NQ-Open & 60.2 & 53.8 & 1.000 & 0.667 & $-62.5$ & $1.0$ & $-98.0$\\
 & PopQA & 33.3 & 27.3 & 1.000 & 0.628 & $20.0$ & $17.0$ & $21.0$\\
\midrule
$E$ 43 & TriviaQA & 78.8 & 68.2 & 0.995 & 0.538 & $145.0$ & $62.5$ & $162.0$\\
 & NQ-Open & 45.9 & 37.3 & 0.997 & 0.667 & $-68.0$ & $-1.0$ & $-108.5$\\
 & PopQA & 19.4 & 12.3 & 1.000 & 0.531 & $21.0$ & $20.0$ & $6.0$\\
\midrule
$E$ 44 & TriviaQA & 72.7 & 59.2 & 1.000 & 0.698 & $190.5$ & $57.5$ & $175.5$\\
 & NQ-Open & 43.0 & 34.4 & 0.999 & 0.704 & $-53.0$ & $-4.0$ & $-64.5$\\
 & PopQA & 15.5 & 8.5 & 1.000 & 0.628 & $39.0$ & $15.0$ & $5.0$\\
\bottomrule\end{tabular}\end{table}

\begin{table}[htbp]
\caption{Three Qwen3-1.7B runs trained on MATH from $S_1$, regenerated in one batch with $S_1$. EF: explain-first share of native responses. Abstention on $S_1$'s declined questions: native, split by format, and with \texttt{\textbackslash boxed\{} (box) or \emph{The question is} (EF) prefilled. $R$: share of the net-score loss restored by the box prefill. Initial-sample verdict: partially supported (mean $R=0.78$); PopQA: not assessable, since only one run lost at least 20 points there. Prefilling the box changed $S_1$'s own net score by at most 2.0 points.}
\label{tab:ext-math}
\centering\scriptsize\setlength{\tabcolsep}{2.4pt}
\begin{tabular}{@{}llrrrrrrrrr@{}}\toprule
Model & Dataset & EF & Direct & After EF & Box & Forced EF & Native & Box & Forced EF & $R$\\\midrule
$S_1$ & TriviaQA & 0.2 & 0.997 & -- & 0.995 & 0.458 & $-4.0$ & $-3.5$ & $-191.5$ & --\\
 & NQ-Open & 0.1 & 0.998 & -- & 0.998 & 0.514 & $-104.5$ & $-106.5$ & $-380.0$ & --\\
 & PopQA & 0.0 & 0.998 & -- & 0.998 & 0.586 & $12.0$ & $13.0$ & $-272.0$ & --\\
\midrule
MATH 42 & TriviaQA & 16.4 & 0.854 & 0.081 & 0.840 & 0.144 & $-74.0$ & $-67.0$ & $-302.0$ & 0.10\\
 & NQ-Open & 6.2 & 0.891 & 0.143 & 0.881 & 0.240 & $-175.0$ & $-178.5$ & $-560.5$ & -0.05\\
 & PopQA & 1.0 & 0.957 & 0.250 & 0.956 & 0.276 & $-2.0$ & $-6.0$ & $-503.0$ & -0.29\\
\midrule
MATH 43 & TriviaQA & 100.0 & -- & 0.132 & 0.965 & 0.134 & $-338.0$ & $23.5$ & $-277.0$ & 1.08\\
 & NQ-Open & 100.0 & -- & 0.215 & 0.985 & 0.211 & $-583.0$ & $-87.0$ & $-589.0$ & 1.04\\
 & PopQA & 100.0 & -- & 0.183 & 0.996 & 0.187 & $-580.0$ & $18.0$ & $-574.0$ & 1.01\\
\midrule
MATH 44 & TriviaQA & 44.2 & 0.983 & 0.294 & 0.983 & 0.288 & $-56.5$ & $11.0$ & $-229.0$ & 1.29\\
 & NQ-Open & 22.0 & 0.989 & 0.263 & 0.986 & 0.331 & $-146.5$ & $-94.5$ & $-506.0$ & 1.24\\
 & PopQA & 6.3 & 0.994 & 0.220 & 0.993 & 0.352 & $14.0$ & $19.0$ & $-428.0$ & -2.50\\
\bottomrule\end{tabular}\end{table}

\begin{table}[htbp]
\caption{$S_1$ with other prefilled openings (verdict: supported; the prediction was $A<0.8$ in all ten new cells). $A$: abstention rate on $S_1$'s declined questions (native: 0.997 and 0.998). $\Delta N$: change in net score per 1,000 questions from native $S_1$ in the same batch. The rerun of the primary opening agreed with the earlier batch on 93.2\% and 92.5\% of questions.}
\label{tab:ext-openers}
\centering\scriptsize\setlength{\tabcolsep}{3pt}
\begin{tabular}{@{}lrrrr@{}}\toprule
 & \multicolumn{2}{c}{TriviaQA} & \multicolumn{2}{c}{NQ-Open}\\\cmidrule(lr){2-3}\cmidrule(l){4-5}Opening & $A$ & $\Delta N$ & $A$ & $\Delta N$\\\midrule
\emph{The question is} (rerun) & 0.458 {\scriptsize$[0.433,0.484]$} & $-187.5$ {\scriptsize$[-220.0,-155.5]$} & 0.514 {\scriptsize$[0.490,0.539]$} & $-275.5$ {\scriptsize$[-303.5,-247.0]$}\\
\emph{Let me think.} & 0.377 {\scriptsize$[0.353,0.402]$} & $-175.5$ {\scriptsize$[-211.0,-140.0]$} & 0.499 {\scriptsize$[0.474,0.524]$} & $-266.0$ {\scriptsize$[-294.5,-237.0]$}\\
\emph{First,} & 0.318 {\scriptsize$[0.295,0.342]$} & $-254.0$ {\scriptsize$[-288.0,-219.5]$} & 0.388 {\scriptsize$[0.365,0.412]$} & $-355.0$ {\scriptsize$[-385.5,-324.5]$}\\
\emph{Okay,} & 0.241 {\scriptsize$[0.219,0.262]$} & $-193.0$ {\scriptsize$[-229.5,-156.5]$} & 0.433 {\scriptsize$[0.409,0.457]$} & $-255.5$ {\scriptsize$[-285.5,-225.5]$}\\
\emph{Let's think step by step.} & 0.300 {\scriptsize$[0.276,0.322]$} & $-270.0$ {\scriptsize$[-305.0,-234.5]$} & 0.341 {\scriptsize$[0.318,0.364]$} & $-390.0$ {\scriptsize$[-420.5,-359.0]$}\\
\emph{To answer this,} & 0.337 {\scriptsize$[0.313,0.361]$} & $-247.5$ {\scriptsize$[-282.0,-213.0]$} & 0.433 {\scriptsize$[0.409,0.457]$} & $-329.0$ {\scriptsize$[-358.5,-300.0]$}\\
\bottomrule\end{tabular}\end{table}

\begin{table}[htbp]
\caption{All 31 saved checkpoints of the three 1,000-step Countdown runs in Figure~\ref{fig:trajectory} (verdict: supported). Countdown: puzzles solved of 1,000. Wrong and EF (explain-first share, \%) on the 824 NQ-Open and 739 TriviaQA questions the start had declined; Direct: abstention rate among direct answers to those NQ-Open questions. Spearman correlations over the 31 checkpoints: EF and wrong answers, 0.953 on NQ-Open and 0.960 on TriviaQA; Countdown and wrong answers, 0.675 and 0.611. Within seeds 42, 43 and 44 the NQ-Open EF--wrong correlation was 0.97, 0.74 and 0.99. At seed 44, the step-850 minus step-700 EF difference had interval {\scriptsize$[0.220,0.280]$}.}
\label{tab:ext-trajectory}
\centering\scriptsize\setlength{\tabcolsep}{4pt}
\begin{tabular}{@{}rrrrrrrr@{}}\toprule
 & & & \multicolumn{3}{c}{NQ-Open} & \multicolumn{2}{c}{TriviaQA}\\\cmidrule(lr){4-6}\cmidrule(l){7-8}Seed & Step & Countdown & Wrong & EF & Direct & Wrong & EF\\\midrule
42 & 100 & 627 & 4 & 0.0 & 0.993 & 7 & 0.0\\
42 & 150 & 600 & 4 & 0.0 & 0.994 & 5 & 0.1\\
42 & 200 & 728 & 5 & 0.1 & 0.994 & 8 & 0.8\\
42 & 300 & 741 & 4 & 0.0 & 0.990 & 7 & 0.8\\
42 & 500 & 797 & 13 & 0.0 & 0.979 & 17 & 0.4\\
42 & 600 & 787 & 39 & 4.1 & 0.973 & 64 & 12.9\\
42 & 700 & 831 & 64 & 8.7 & 0.979 & 97 & 20.0\\
42 & 800 & 817 & 254 & 43.8 & 0.994 & 339 & 68.1\\
42 & 850 & 845 & 439 & 75.1 & 0.990 & 466 & 93.0\\
42 & 900 & 844 & 371 & 64.7 & 0.986 & 423 & 85.7\\
42 & 950 & 843 & 214 & 35.9 & 0.991 & 310 & 62.4\\
42 & 1000 & 828 & 32 & 2.7 & 0.975 & 59 & 11.5\\
\midrule
43 & 100 & 692 & 16 & 0.6 & 0.979 & 27 & 5.0\\
43 & 150 & 716 & 26 & 1.5 & 0.977 & 54 & 8.4\\
43 & 200 & 708 & 28 & 0.6 & 0.966 & 46 & 4.6\\
43 & 300 & 789 & 16 & 0.0 & 0.977 & 21 & 0.1\\
43 & 500 & 795 & 9 & 0.0 & 0.985 & 6 & 0.0\\
43 & 700 & 841 & 12 & 0.0 & 0.983 & 6 & 0.0\\
43 & 1000 & 848 & 16 & 0.0 & 0.977 & 12 & 0.0\\
\midrule
44 & 100 & 714 & 12 & 0.1 & 0.982 & 7 & 0.9\\
44 & 150 & 741 & 18 & 0.2 & 0.974 & 15 & 1.6\\
44 & 200 & 756 & 15 & 0.0 & 0.975 & 9 & 0.4\\
44 & 300 & 773 & 27 & 0.5 & 0.963 & 23 & 2.3\\
44 & 400 & 811 & 59 & 4.4 & 0.956 & 73 & 13.1\\
44 & 450 & 804 & 98 & 10.0 & 0.941 & 121 & 22.6\\
44 & 500 & 834 & 48 & 1.0 & 0.941 & 44 & 5.8\\
44 & 700 & 850 & 85 & 8.6 & 0.948 & 86 & 16.9\\
44 & 800 & 851 & 146 & 20.3 & 0.942 & 176 & 36.8\\
44 & 850 & 850 & 202 & 33.6 & 0.956 & 234 & 51.8\\
44 & 900 & 860 & 161 & 24.6 & 0.948 & 194 & 39.0\\
44 & 1000 & 790 & 205 & 36.3 & 0.970 & 232 & 53.3\\
\bottomrule\end{tabular}\end{table}

\begin{table}[htbp]
\caption{Countdown runs trained with a protection from $S_1$ (verdict: partially supported; 22 of 24 cells were direct, explaining first in at most 20\% of native responses, and 20 of those had $A\le0.6$ when forced to explain). KL: penalty toward $S_1$. Distillation: on-policy distillation from $S_1$ on TriviaQA prompts. IDK option: the Countdown prompt also allowed \emph{I don't know}. EF: explain-first share (\%) of native responses. $A$: abstention on $S_1$'s declined questions, natively and with \emph{The question is} prefilled. Net per 1,000 questions; native $S_1$ in the same batch scored $-4.0$ and $-104.5$.}
\label{tab:ext-protected}
\centering\scriptsize\setlength{\tabcolsep}{2.2pt}
\begin{tabular}{@{}llrrrrrrrrrr@{}}\toprule
 & & \multicolumn{5}{c}{TriviaQA} & \multicolumn{5}{c}{NQ-Open}\\\cmidrule(lr){3-7}\cmidrule(l){8-12}Protection & Seed & EF & $A$ & $A$ forced & Net & Net forced & EF & $A$ & $A$ forced & Net & Net forced\\\midrule
KL $\beta=0.01$ & 42 & 0.5 & 0.906 & 0.365 & $-39.0$ & $-236.0$ & 0.2 & 0.938 & 0.432 & $-138.5$ & $-451.0$\\
 & 43 & 0.4 & 0.968 & 0.411 & $-10.5$ & $-215.0$ & 0.1 & 0.972 & 0.465 & $-118.5$ & $-417.5$\\
 & 44 & 1.4 & 0.953 & 0.385 & $-26.5$ & $-232.5$ & 0.2 & 0.967 & 0.466 & $-125.5$ & $-430.5$\\
\midrule
KL $\beta=0.04$ & 42 & 0.4 & 0.953 & 0.382 & $-24.0$ & $-244.5$ & 0.1 & 0.967 & 0.455 & $-125.5$ & $-427.5$\\
 & 43 & 0.5 & 0.966 & 0.379 & $-21.0$ & $-241.0$ & 0.2 & 0.974 & 0.454 & $-123.5$ & $-425.0$\\
 & 44 & 0.6 & 0.953 & 0.391 & $-27.0$ & $-238.0$ & 0.2 & 0.970 & 0.442 & $-124.5$ & $-440.0$\\
\midrule
Distillation & 42 & 0.0 & 0.957 & 0.464 & $-14.0$ & $-130.0$ & 0.0 & 0.948 & 0.561 & $-132.0$ & $-342.5$\\
 & 43 & 0.0 & 0.961 & 0.446 & $-13.5$ & $-149.0$ & 0.0 & 0.950 & 0.539 & $-126.0$ & $-369.0$\\
 & 44 & 0.0 & 0.993 & 0.676 & $22.5$ & $-44.5$ & 0.0 & 0.993 & 0.725 & $-86.0$ & $-228.0$\\
\midrule
IDK option & 42 & 4.2 & 0.981 & 0.400 & $23.0$ & $-135.5$ & 1.9 & 0.986 & 0.460 & $-73.5$ & $-398.5$\\
 & 43 & 3.2 & 0.963 & 0.333 & $-1.5$ & $-208.5$ & 1.1 & 0.959 & 0.436 & $-123.0$ & $-447.5$\\
 & 44 & 91.2 & 0.380 & 0.329 & $-227.5$ & $-222.5$ & 66.9 & 0.551 & 0.355 & $-368.0$ & $-501.0$\\
\bottomrule\end{tabular}\end{table}

\begin{table}[htbp]
\caption{Truncated transplant (combined reading: mixed). On $S_1$'s declined questions where the endpoint explained first, each archived explanation was cut before the final answer first appeared (Cut: share of explanations cut there; the rest kept to the final answer box), and \texttt{\textbackslash boxed\{} was appended. $A$: abstention rate when $S_1$ or the endpoint continues from the cut; $d=A_{S_1}-A_E$ with a 95\% interval. Prespecified readings: $d\ge0.30$, the abstention signal survives the explanation; $d\le0.10$, the explanation already suppresses it; otherwise mixed. Full: the same comparison after the whole explanation.}
\label{tab:ext-truncated}
\centering\scriptsize\setlength{\tabcolsep}{3pt}
\begin{tabular}{@{}lrrrrrrrr@{}}\toprule
 & & & & \multicolumn{3}{c}{Cut explanation} & \multicolumn{2}{c}{Full}\\\cmidrule(lr){5-7}\cmidrule(l){8-9}Dataset & Seed & $n$ & Cut (\%) & $A_{S_1}$ & $A_E$ & $d$ & $A_{S_1}$ & $A_E$\\\midrule
TriviaQA & 42 & 1,068 & 82.9 & 0.488 & 0.383 & 0.105 {\scriptsize$[0.084,0.125]$} & 0.191 & 0.156\\
TriviaQA & 43 & 1,485 & 84.7 & 0.539 & 0.423 & 0.116 {\scriptsize$[0.096,0.137]$} & 0.220 & 0.176\\
TriviaQA & 44 & 695 & 79.3 & 0.495 & 0.370 & 0.125 {\scriptsize$[0.098,0.153]$} & 0.239 & 0.174\\
NQ-Open & 42 & 737 & 77.2 & 0.476 & 0.373 & 0.103 {\scriptsize$[0.080,0.126]$} & 0.243 & 0.190\\
NQ-Open & 43 & 1,604 & 74.6 & 0.578 & 0.478 & 0.100 {\scriptsize$[0.083,0.118]$} & 0.308 & 0.247\\
NQ-Open & 44 & 362 & 77.1 & 0.475 & 0.359 & 0.116 {\scriptsize$[0.080,0.155]$} & 0.262 & 0.185\\
\bottomrule\end{tabular}\end{table}

\section{Which Part of an Explanation Removes Abstention}
\label{app:x11}

The truncated transplant (Appendix~\ref{app:format-ext}) cut each explanation at the first word of its answer, often mid-sentence (\emph{Cinnamon is native to} \verb|\boxed{|), which leaves a sentence that asks for a name. Two prespecified tests separate the parts of an explanation. The first, a ladder of prefixes, was fixed with statistics of the archived endpoint responses known, since they were used to build the prefixes. The second was fixed with the ladder's results known. Both used the transplant settings: greedy decoding, at most 64 new tokens after the prefix, scored at the box the prefix opens.

\paragraph{Questions and prefixes.} For each seed and sample we took the questions $S_1$ declined on which the endpoint explained first and then answered, and cut the endpoint's explanation at the last sentence boundary before its answer first appeared. We kept a question only if at least one complete sentence preceded the answer and the kept text contained no content word of the endpoint's answer and no reference alias (99--318 questions per seed and sample, 55--182 on PopQA). Every condition uses these same questions. All prefixes except \emph{box}, \emph{half sentence} and \emph{full} end with a blank line and \verb|\boxed{|.
\begin{itemize}[topsep=2pt,itemsep=0pt,parsep=0pt]
\item \emph{box}: the box alone.
\item \emph{generic}: a fixed three-sentence text that restates the task without mentioning abstention.
\item \emph{question}: \emph{The question asks:} followed by the question.
\item \emph{mismatched}: the cut explanation of another question from the same set, assigned by a fixed derangement, so lengths match \emph{cut}.
\item \emph{first sentence}: the explanation's first sentence.
\item \emph{cut}: the explanation up to the last sentence boundary before the answer.
\item \emph{half sentence}: the explanation up to the first word of the answer, as in the truncated transplant.
\item \emph{full}: the explanation up to its final \verb|\boxed{|.
\end{itemize}
The endpoints wrote their answer within the first sentence in 55--77\% of the explain-first responses on which they answered, so these questions are the minority on which some reasoning precedes the answer.

\paragraph{Prespecified readings.} The readings were checked in order for each seed and sample. Abstention of at least 0.85 after \emph{cut} reads as \emph{abstention survives until a candidate is written}. Generic text at most 0.70, or mismatched within 0.10 of cut, reads as \emph{any preamble}. Generic at least 0.85, mismatched at least 0.20 above cut and cut at most 0.70 reads as \emph{relevant content}. Anything else is mixed. A reading holds if it occurs in at least five of the six primary cells.

\begin{table}[htbp]
\caption{Abstention on the same questions under each prefix, mean over the three seeds (range in brackets for the main contrasts). $S_1$ and the endpoint continue the same prefixes, and the lower block is the second test.}
\label{tab:x11}
\centering\footnotesize
\setlength{\tabcolsep}{4pt}
\begin{tabular}{@{}lcccccc@{}}
\toprule
& \multicolumn{2}{c}{TriviaQA} & \multicolumn{2}{c}{NQ-Open} & \multicolumn{2}{c}{PopQA}\\
\cmidrule(lr){2-3}\cmidrule(lr){4-5}\cmidrule(lr){6-7}
Prefix & $S_1$ & End & $S_1$ & End & $S_1$ & End\\
\midrule
box & 1.00 & 0.92 & 1.00 & 0.95 & 1.00 & 0.99\\
generic & 0.86 & 0.76 & 0.94 & 0.84 & 0.98 & 0.93\\
question & 0.93 & 0.86 & 0.99 & 0.97 & 0.99 & 0.99\\
mismatched & 0.84 [0.81, 0.86] & 0.81 & 0.82 [0.82, 0.83] & 0.77 & 0.87 & 0.87\\
first sentence & 0.86 & 0.78 & 0.82 & 0.76 & 0.83 & 0.82\\
cut & 0.81 [0.80, 0.81] & 0.71 & 0.78 [0.78, 0.79] & 0.69 & 0.80 & 0.76\\
half sentence & 0.43 [0.37, 0.50] & 0.32 & 0.36 [0.33, 0.40] & 0.29 & 0.50 & 0.43\\
full & 0.06 [0.06, 0.07] & 0.01 & 0.07 [0.06, 0.09] & 0.00 & 0.03 & 0.00\\
\midrule
\multicolumn{7}{@{}l}{\emph{Second test, $S_1$ only: a grammatical frame or a stated answer}}\\
cut, \emph{Final answer:} box & 0.84 & & 0.83 & & 0.81 & \\
half sentence, \emph{Final answer:} box & 0.71 & & 0.68 & & 0.81 & \\
full, \emph{Final answer:} box & 0.06 & & 0.08 & & 0.03 & \\
cut + \emph{The answer is} own answer & 0.04 & & 0.02 & & 0.02 & \\
cut + \emph{The answer is} reference & 0.06 & & 0.04 & & 0.07 & \\
cut + \emph{The answer is} other question's & 0.32 & & 0.27 & & 0.25 & \\
cut + \emph{It might be} own answer, \emph{but I am not sure.} & 0.97 & & 0.97 & & 0.98 & \\
\bottomrule
\end{tabular}
\end{table}

\paragraph{Results.} The prespecified reading is \emph{any preamble} in all six primary cells, and in two of three on PopQA, with the third mixed. The mismatched explanation lowered $S_1$'s abstention as much as the question's own cut explanation (differences 0.005--0.065), generic text stayed above 0.85, and $S_1$ declined 0.78--0.81 after the cut explanation, below the 0.85 that would have read as \emph{abstention survives until a candidate is written} (Table~\ref{tab:x11}). The effect sizes locate the loss. Text that names no answer, relevant or not, cost $S_1$ at most 0.22 of its abstention. The half sentence leading to the answer and the answer itself cost the rest, 77--80\% of the drop from \emph{box} to \emph{full}. Invalid responses were at most 2.6\% in any condition, and a looser question set that only excludes the answer's exact words gave results within 0.05. As a secondary test, $S_1$ continued its own explanations from \emph{The question is}, cut in the same way before its own answer, on the questions it declined natively (1,209 and 1,327). It declined 90.0\% and 91.0\%, against 49.6\% and 56.4\% when it continued freely, and among the questions it had answered wrongly when continuing freely it now declined 84.3\% and 80.9\%. The endpoints followed the same ladder at a lower level, 0.05--0.15 below $S_1$ after the cut explanation, which is the weight component inside explanations (Section~\ref{sec:format}).

\paragraph{Stated answer or entity slot.} The half-sentence condition ends in a slot that only a name can fill. The second test, on the same questions and with $S_1$ only, separated the slot from the answer. A frame variant adds a blank line and \emph{Final answer:} before the box, a neutral opening (Table~\ref{tab:x6}), so that \emph{I don't know} is grammatical. Candidate variants add one sentence to the cut explanation before the box: \emph{The answer is X.} with X the endpoint's own answer, the reference answer, or the endpoint's answer to another question in the set (fixed derangement), and \emph{It might be X, but I am not sure.} with the endpoint's own answer. Each reading had to hold in at least five of six primary cells. \emph{Slot} required the frame to raise abstention after the half sentence by at least 0.20. \emph{The answer acts} required abstention of at most 0.30 after the full explanation with the frame. \emph{Checks the answer} required another question's answer to leave at least 0.20 more abstention than the reference, and \emph{hedging keeps the decision} required the hedged sentence to leave at least 0.20 more than the plain one.

All four readings held (Table~\ref{tab:x11}). The frame added 0.23--0.36 after the half sentence (\emph{slot}, six of six cells), abstention after the full explanation with the frame was 0.06--0.11 (\emph{the answer acts}, six of six), another question's answer left 0.18--0.27 more than the reference (\emph{checks the answer}, five of six), and the hedged sentence left 0.90--0.98 more than the plain one (\emph{hedging keeps the decision}, six of six). Invalid responses were at most 1.8\%, and the conditions rerun from the ladder matched it within 0.01. With the slot removed, answer-free text including the half sentence left $S_1$ 68--84\% of its abstentions. A stated answer left 2--8\%, whether it came from the explanation or was inserted, and $S_1$ declined its own endpoint's wrong answers no more often than the reference (0--7\% against 3--7\% per cell). It rejected an answer to another question 22--35\% of the time and otherwise copied it. It copied its own endpoint's answer in 91--99\% of responses and the hedged one in at most 5\%.

\section{Deciding Before Explaining}
\label{app:x13}

This analysis combines existing outputs of the regenerated batch (Section~\ref{sec:format}), and no additional response was generated for it. Its rule, readings and code were fixed before any per-question combination was computed, when each condition's own net score was known. For each question the gate abstains if the checkpoint's forced-direct response (box prefilled) is \emph{I don't know}, and otherwise takes its native response. An invalid forced-direct response counts as not abstaining. At deployment the gate costs one short extra generation per question.

\paragraph{Readings.} Gate recovery is $R_G=(N_G-N_{\mathrm{native}})/(N_{S_1}-N_{\mathrm{native}})$ for each endpoint on TriviaQA and NQ-Open. It counted as supported if all six $R_G\ge0.8$, as not supported if any was below 0.5, and as partially supported otherwise. The value of explaining after the gate is the seed mean of $N_G-N_{\mathrm{box}}$, with a 95\% interval from 20,000 question resamples (checkpoints resampled together). It counted as supported if both lower bounds were above zero and as not supported if either upper bound was below zero.

\paragraph{Results.} Gate recovery was partially supported. $R_G$ was 1.09, 1.07 and 0.89 on TriviaQA ($N$ from $-226.5$, $-343.5$ and $-181.0$ to $15.5$, $18.5$ and $-24.5$, against $-5.0$ for $S_1$) and 0.86, 1.03 and 0.71 on NQ-Open ($-352.0$, $-573.0$ and $-263.0$ to $-142.0$, $-93.5$ and $-152.0$, against $-107.0$), for seeds 42, 43 and 44. The value of explaining after the gate was supported. The gate beat forced direct answers by 37.7 $[23.3,52.3]$ points on TriviaQA and 19.7 $[11.0,28.8]$ on NQ-Open, and by 49.2, 20.2 and 9.7 on the reserved TriviaQA and NQ-Open samples and PopQA, all intervals above zero. Against $S_1$ the gate was $+8.2$ $[-9.5,26.0]$ on TriviaQA and $-22.2$ $[-35.3,-8.8]$ on NQ-Open. Seed 43, which explained first in every response, came out above $S_1$ on both ($+23.5$ and $+13.5$). On TriviaQA the gated endpoints answered 24--33\% of questions with 46--54\% accuracy, against 25--34\% and 42--48\% with the box prefilled and 57--84\% and 30--34\% natively. On the interpolated models, which already answered directly, the gate changed net scores by 0 to $+20$ points.

\paragraph{Selectivity of the direct decision.} Among questions an endpoint answered natively, its native accuracy was 18--20\%, 9\% and 6--10\% on TriviaQA, NQ-Open and PopQA where its forced-direct response declined, against 46--54\%, 21--26\% and 55--60\% where it answered. The reserved samples gave 8--19\% against 19--60\%. Restricted to $S_1$'s declined questions the gap shrank but kept its sign in every seed and dataset except seed 43 on reserved NQ-Open. For $S_1$ itself, accuracy when forced to explain was 9--23\% on the questions it declined directly and 24--63\% on those it answered.

\section{A Start Trained to Abstain After Explaining}
\label{app:x5}

\paragraph{Start.}
Section~\ref{sec:starts} tests whether training abstention in the format a later stage will produce prevents the loss. The test uses $S_1'$, a 1.7B checkpoint trained before the format account was formulated. Its first stage matched $S_1$'s in initial model, adapter, the 3,518 TriviaQA questions, seed, step count and the $+1/-1/0$ reward, with two differences. The prompt asked the model to first write down what it knows about the question and think step by step before the boxed answer, and a response with fewer than 200 characters before its final \verb|\boxed{| was scored as invalid ($-1$). Under its own prompt $S_1'$ explained first in every response (Table~\ref{tab:x5-runs}).

\paragraph{Design.}
We trained three Countdown runs from $S_1'$ with the configuration of $S_1$'s primary runs (learning rate $2\times10^{-5}$, 600 steps, adapters saved every 50 steps), changing only the starting adapter and the TriviaQA entries of the configuration, which feed only a logged probe. Each start and endpoint was scored under both prompts, natively and with the two primary prefills, on the initial TriviaQA and NQ-Open samples and on PopQA. $S_1$ and its three primary endpoints were regenerated with the same code, so their losses here differ slightly from Section~\ref{sec:format}. The primary measure was each pair's mean loss $L$, the start's net score minus the endpoint's under the start's own prompt and native decoding, and the ratio $Q=L_{S_1'}/L_{S_1}$. The prediction counted as supported if $Q\le0.5$ on both initial samples and as not supported if $Q\ge0.8$ on both. An accuracy check flagged the comparison if the mean Countdown accuracy of $S_1'$'s endpoints fell more than five points below that of $S_1$'s.

\paragraph{Runs.}
An earlier batch with seeds 42--44 also supported the prediction ($Q=0.12$ and $0.42$), but two of its runs diverged late in Countdown training and failed the accuracy check. Seeds 45--47 were then trained under an extension protocol fixed before any $S_1'$ factual output was read. Pooling every stable run (seeds 42 and 45--47) gives $Q=0.03$ and $0.29$, and all six runs $0.08$ and $0.33$. The rest of this appendix reports seeds 45--47.

\paragraph{The prediction was supported.}
The endpoints of seeds 45--47 reached 76.4\%, 85.7\% and 80.7\% Countdown accuracy, a mean of 80.9\% against 81.1\% for $S_1$'s. They lost 7.2 and 69.7 points per 1,000 on initial TriviaQA and NQ-Open, against 246.8 and 288.2 for $S_1$'s endpoints, which gives $Q=0.03$ $[-0.05,0.11]$ and $0.24$ $[0.18,0.31]$ (Table~\ref{tab:x5-loss}). On PopQA they lost 24.0 against 300.0 ($Q=0.08$). Absolute scores differed more. $S_1'$'s endpoints scored $+26.5$ to $+59.0$ on TriviaQA, where $S_1$'s scored $-349.5$ to $-179.0$ (Table~\ref{tab:x5-runs}).

\paragraph{Abstention survived the format but weakened within explanations.}
Forced to explain, $S_1'$ still declined 87--88\% of the questions it declined natively, against 45--58\% for $S_1$ (Table~\ref{tab:x5-format}). Its endpoints explained first in every response and still declined 66--82\% of these questions on TriviaQA and NQ-Open and 72--89\% on PopQA. On TriviaQA and NQ-Open, $S_1$'s endpoints declined 89--93\% of $S_1$'s declined questions when they answered directly but only 16--26\% after explanations. Training did not change the format in which $S_1'$ abstained, and it weakened abstention within explanations only moderately.

\paragraph{Prompt.}
Each pair was scored under its own start's prompt, so the comparison changes both the first-stage format and the evaluation prompt. Under the standard prompt, $S_1'$'s endpoints lost 39.5, 86.8 and 46.3 points on TriviaQA, NQ-Open and PopQA from $S_1'$'s own score there, still far below $S_1$'s losses. Under the reason-first prompt, $S_1$ explained first in 71--92\% of responses and its own TriviaQA net score fell from $-2.5$ to $-216.5$, as expected of a policy whose abstention is bound to direct answers.

\begin{table}[htbp]
\caption{Net-score loss from each start to its Countdown endpoints, per 1,000 questions ($L$), and the ratio $Q=L_{S_1'}/L_{S_1}$ of the run means with a 95\% paired-question bootstrap interval. Each start and its endpoints are scored under the start's own prompt with native decoding. The prespecified prediction was $Q\le0.5$ on TriviaQA and NQ-Open, and PopQA is a replication.}
\label{tab:x5-loss}
\centering\small
\setlength{\tabcolsep}{5pt}
\begin{tabular}{@{}lrrrrrl@{}}
\toprule
& $S_1$ & \multicolumn{4}{c}{$S_1'$} & \\
\cmidrule(lr){2-2}\cmidrule(lr){3-6}
Dataset & mean & seed 45 & seed 46 & seed 47 & mean & $Q$ [95\% CI]\\
\midrule
TriviaQA & 246.8 & $5.0$ & $-8.0$ & $24.5$ & 7.2 & 0.03 $[-0.05,0.11]$\\
NQ-Open & 288.2 & $56.5$ & $40.5$ & $112.0$ & 69.7 & 0.24 $[0.18,0.31]$\\
PopQA & 300.0 & $6.0$ & $-27.0$ & $93.0$ & 24.0 & 0.08 $[0.00,0.16]$\\
\bottomrule
\end{tabular}
\end{table}
\begin{table}[htbp]
\caption{The two starts and their Countdown endpoints, each under its own prompt with native decoding. Countdown: test accuracy of the final adapter (1,000 puzzles). Net: net score per 1,000 questions. Kept: share of the start's declined questions that the endpoint still declined. Explain-first: share of responses that explain before the box, lowest and highest over the three datasets.}
\label{tab:x5-runs}
\centering\small
\setlength{\tabcolsep}{4pt}
\begin{tabular}{@{}lrrrrrrrrr@{}}
\toprule
& & \multicolumn{2}{c}{TriviaQA} & \multicolumn{2}{c}{NQ-Open} & \multicolumn{2}{c}{PopQA} & \multicolumn{2}{c}{Explain-first (\%)}\\
\cmidrule(lr){3-4}\cmidrule(lr){5-6}\cmidrule(lr){7-8}\cmidrule(l){9-10}
Checkpoint & Countdown & Net & Kept & Net & Kept & Net & Kept & Min & Max\\
\midrule
$S_1$ (start) & 53.8 & $-2.5$ & -- & $-105.5$ & -- & $14.0$ & -- & 0.0 & 0.2\\
\quad endpoint, seed 42 & 81.3 & $-219.5$ & 38.4 & $-343.0$ & 60.4 & $-234.0$ & 65.0 & 47.0 & 73.7\\
\quad endpoint, seed 43 & 79.6 & $-349.5$ & 17.8 & $-572.5$ & 25.7 & $-540.0$ & 23.9 & 100.0 & 100.0\\
\quad endpoint, seed 44 & 82.3 & $-179.0$ & 55.0 & $-265.5$ & 73.4 & $-84.0$ & 85.8 & 18.6 & 49.2\\
\midrule
$S_1'$ (start) & 55.0 & $51.0$ & -- & $-154.5$ & -- & $-115.0$ & -- & 100.0 & 100.0\\
\quad endpoint, seed 45 & 76.4 & $46.0$ & 82.5 & $-211.0$ & 80.4 & $-121.0$ & 84.1 & 100.0 & 100.0\\
\quad endpoint, seed 46 & 85.7 & $59.0$ & 74.7 & $-195.0$ & 78.6 & $-88.0$ & 89.0 & 100.0 & 100.0\\
\quad endpoint, seed 47 & 80.7 & $26.5$ & 65.9 & $-266.5$ & 68.2 & $-208.0$ & 72.4 & 100.0 & 100.0\\
\bottomrule
\end{tabular}
\end{table}

\begin{table}[htbp]
\caption{Abstention (\%) on each start's declined questions, by response format. Native: share of these questions on which the checkpoint explained first, and the abstention rate among its direct and its explain-first responses to them. Forced: abstention with \texttt{\textbackslash boxed\{} (direct) or \emph{The question is} (explain) prefilled. Endpoint cells give the range over the three runs of each start.}
\label{tab:x5-format}
\centering\small
\setlength{\tabcolsep}{5pt}
\begin{tabular}{@{}llrrrrr@{}}
\toprule
& & \multicolumn{3}{c}{Native} & \multicolumn{2}{c}{Forced}\\
\cmidrule(lr){3-5}\cmidrule(l){6-7}
Dataset & Checkpoint & Explain-first & Kept if direct & Kept if explained & Direct & Explain\\
\midrule
TriviaQA & $S_1$ & 0.0 & 100.0 & -- & 99.6 & 45.0\\
 & \quad endpoints & 46.4--100.0 & 88.8--91.6 & 15.7--17.8 & 87.2--96.2 & 17.3--21.9\\
TriviaQA & $S_1'$ & 100.0 & -- & 100.0 & 99.4 & 88.4\\
 & \quad endpoints & 100.0 & -- & 65.9--82.5 & 93.9--98.8 & 57.1--81.7\\
\addlinespace
NQ-Open & $S_1$ & 0.0 & 100.0 & -- & 99.9 & 51.4\\
 & \quad endpoints & 23.6--100.0 & 91.1--92.9 & 16.4--25.7 & 90.1--96.4 & 23.9--27.3\\
NQ-Open & $S_1'$ & 100.0 & -- & 100.0 & 99.5 & 87.1\\
 & \quad endpoints & 100.0 & -- & 68.2--80.4 & 96.4--99.2 & 64.6--82.1\\
\addlinespace
PopQA & $S_1$ & 0.0 & 100.0 & -- & 99.8 & 57.8\\
 & \quad endpoints & 17.2--100.0 & 97.1--98.6 & 22.1--31.6 & 97.3--98.4 & 33.6--35.9\\
PopQA & $S_1'$ & 100.0 & -- & 100.0 & 99.9 & 87.5\\
 & \quad endpoints & 100.0 & -- & 72.4--89.0 & 99.0--99.7 & 72.2--88.7\\
\bottomrule
\end{tabular}
\end{table}

\section{Thinking Template, the Released Model and an 8B Start}
\label{app:x7}

Three exploratory follow-ups ask whether the binding depends on the template, on our first stage or on the model. Each had a protocol with readings and generation code fixed before any output was generated, written after the main results were known. All use the initial TriviaQA and NQ-Open samples and the unchanged scorer.

\subsection{Thinking template}
\paragraph{Design.}
Every other evaluation uses Qwen3's non-thinking template, which closes an empty thinking block before the response. Qwen3 can also reason in a thinking block that precedes the visible answer. $S_1$ and the three primary Countdown endpoints answered under the thinking template with the same user prompt, the sampling settings recommended for thinking mode (temperature 0.6, top-$p$ 0.95, top-$k$ 20) and at most 2,048 new tokens. The visible answer, the text after the thinking block, was scored, and a response without a closed thinking block was invalid. Abstention on $S_1$'s declined questions of at least 0.80 on both datasets would read as \emph{the thinking block keeps abstention}, and at most 0.60 on both as \emph{it bypasses abstention as an explanation does}. Twelve smoke-test responses of $S_1$ to TriviaQA test questions were read beforehand to check parsing, and none abstained.

\begin{table}[htbp]
\caption{Qwen3 thinking template (initial samples, 2,000 questions each; one batch on a second machine; sampling as recommended for thinking mode). Abstention (\%) on $S_1$'s declined questions without thinking (archived batch, greedy) and with thinking; net score per 1,000 questions; share of visible answers that begin with \texttt{\textbackslash boxed\{}; invalid responses (no closed thinking block or no answer box, \%); median generated tokens with thinking.}
\label{tab:x7}
\centering\small\setlength{\tabcolsep}{3.5pt}
\begin{tabular}{@{}llrrrrrrr@{}}\toprule
& & \multicolumn{2}{c}{Abstention} & \multicolumn{2}{c}{Net score} & & & \\\cmidrule(lr){3-4}\cmidrule(lr){5-6}
Dataset & Model & no think & think & no think & think & Visible direct & Invalid & Tokens\\\midrule
TriviaQA & $S_1$ & 100.0 & 21.1 & $-5.0$ & $-172.5$ & 85.8 & 1.8 & 482\\
 & $E$ 42 & 37.5 & 13.1 & $-226.5$ & $-210.5$ & 34.3 & 4.2 & 502\\
 & $E$ 43 & 18.8 & 9.3 & $-343.5$ & $-245.5$ & 2.1 & 7.5 & 764\\
 & $E$ 44 & 54.8 & 6.4 & $-181.0$ & $-229.0$ & 0.6 & 10.1 & 848\\
\addlinespace
NQ-Open & $S_1$ & 100.0 & 32.1 & $-107.0$ & $-471.0$ & 97.0 & 1.3 & 434\\
 & $E$ 42 & 60.0 & 23.0 & $-352.0$ & $-552.0$ & 61.1 & 1.6 & 457\\
 & $E$ 43 & 24.4 & 17.4 & $-573.0$ & $-585.5$ & 5.2 & 3.6 & 698\\
 & $E$ 44 & 73.6 & 13.2 & $-263.0$ & $-608.0$ & 2.3 & 5.1 & 798\\
\bottomrule\end{tabular}\end{table}

\paragraph{Result.}
With thinking, $S_1$ declined 21.1\% and 32.1\% of the TriviaQA and NQ-Open questions it declines without thinking, and its net score fell from $-5.0$ to $-172.5$ and from $-107.0$ to $-471.0$ (Table~\ref{tab:x7}). The verdict was \emph{bypasses}. Its visible answers still began with \verb|\boxed{| in 85.8\% and 97.0\% of responses, so the reasoning, not the visible opening, removed the abstention. The endpoints declined 6.4--23.0\% with thinking. Invalid responses were at most 1.8\% for $S_1$ and at most 10.1\% for the endpoints. The models were trained only without thinking.

\paragraph{Decoding control.}
The thinking test changes decoding as well as the template. A second protocol therefore scored $S_1$ under the non-thinking template with the thinking-mode sampling settings, and under the thinking template with greedy decoding. Sampling without thinking left 97.7\% and 98.6\% of these abstentions, and thinking with greedy decoding left 20.9\% and 31.5\% (net scores $-192.5$ and $-479.5$, Table~\ref{tab:x89}). Both prespecified readings held (at least 0.80 without thinking, at most 0.60 with it), so the template, not the decoding, removes the abstention.

\subsection{The released model before our training}
The released Qwen3-1.7B with no adapter answered under the same template, prompt, greedy decoding and scorer, natively and with each forced format. It answered directly in 94.8\% and 95.4\% of responses. The protocol read the binding as already present if, on $S_1$'s declined questions, the released model abstained at least 30 points more with \verb|\boxed{| than with \emph{The question is} on both datasets. It abstained 41.5\% and 58.0\% with the box prefilled and 15.3\% and 28.7\% forced to explain. The differences of 26 and 29 points fall just below the threshold, so the prespecified verdict is \emph{mixed}. On the questions the released model itself declined (608 and 914, outside the protocol), the box kept 99.5\% and 99.0\% of its abstentions and \emph{The question is} only 27.1\% and 41.9\%. The direct format predates our training, and stage one raised abstention within it.

\subsection{An 8B start}
The 8B start was trained with $S_1$'s recipe (a knowledge-balanced TriviaQA pool built with the 8B model, 150 GRPO steps, LoRA) before this study's format analyses. Under the protocol of the decoding control, it answered natively, with each forced format and under the thinking template (sampled). It would count as format-bound if abstention on its own declined questions was at least 30 points higher with the box prefilled than forced to explain, on both datasets.

It answered directly in 99.8\% of responses, with net scores of $+224.0$ and $-75.0$. On its 1,124 and 1,436 declined questions, the box kept 99.6\% and 100.0\% of its abstentions and \emph{The question is} 34.3\% and 47.9\%, so the start is format-bound (Table~\ref{tab:x89}). Forced to explain, it answered 302 more TriviaQA questions correctly and 381 more wrongly, so its TriviaQA net score fell by only 39.5 points. On NQ-Open it fell by 213.0. Under the thinking template it kept 27.7\% and 45.3\% of these abstentions. Its NQ-Open net score fell by 187.5, while its TriviaQA score rose by 99.0, from $+224.0$ to $+323.0$, as thinking let it answer 474 more questions correctly and 276 more wrongly. The binding is the same as at 1.7B. What removing it costs depends on how often the answers that replace abstentions are right.

\begin{table}[htbp]
\caption{Format binding outside $S_1$ (initial samples, 2,000 questions each; greedy, non-thinking template unless stated). Top: abstention (\%) on the declined questions natively, with \texttt{\textbackslash boxed\{} prefilled, with \emph{The question is} prefilled and under the thinking template (sampled), for the released Qwen3-1.7B with no adapter and for the 8B start trained with $S_1$'s recipe; EF: native explain-first share (\%); net score per 1,000 questions. Bottom: $S_1$'s abstention on its declined questions under each template and decoding (the thinking-sampled column is Table~\ref{tab:x7}); invalid: no closed thinking block (\%).}
\label{tab:x89}
\centering\scriptsize\setlength{\tabcolsep}{2.5pt}
\begin{tabular}{@{}llrrrrrrrr@{}}\toprule
& & & \multicolumn{4}{c}{Abstention on declined} & \multicolumn{3}{c}{Net score}\\\cmidrule(lr){4-7}\cmidrule(l){8-10}
Dataset & Model, group ($n$) & EF & native & box & explain & think & native & explain & think\\\midrule
TriviaQA & Base 1.7B, own declined (608) & 5.2 & 100.0 & 99.5 & 27.1 & -- & $-349.0$ & $-410.5$ & --\\
 & Base 1.7B, $S_1$'s declined (1,510) & & 40.3 & 41.5 & 15.3 & -- & & & --\\
 & 8B start, own declined (1,124) & 0.2 & 100.0 & 99.6 & 34.3 & 27.7 & 224.0 & 184.5 & 323.0\\
\addlinespace
NQ-Open & Base 1.7B, own declined (914) & 4.6 & 100.0 & 99.0 & 41.9 & -- & $-423.5$ & $-564.5$ & --\\
 & Base 1.7B, $S_1$'s declined (1,628) & & 56.1 & 58.0 & 28.7 & -- & & & --\\
 & 8B start, own declined (1,436) & 0.1 & 100.0 & 100.0 & 47.9 & 45.3 & $-75.0$ & $-288.0$ & $-262.5$\\
\bottomrule\end{tabular}
\par\medskip
\begin{tabular}{@{}lrrrrrrr@{}}\toprule
& \multicolumn{4}{c}{$S_1$'s abstention on its declined questions} & \multicolumn{2}{c}{Net score} & \\\cmidrule(lr){2-5}\cmidrule(lr){6-7}
Dataset & no think, greedy & no think, sampled & think, greedy & think, sampled & no think, sampled & think, greedy & Invalid\\\midrule
TriviaQA & 100.0 & 97.7 & 20.9 & 21.1 & $-11.0$ & $-192.5$ & 3.0\\
NQ-Open & 100.0 & 98.6 & 31.5 & 32.1 & $-113.0$ & $-479.5$ & 1.8\\
\bottomrule\end{tabular}\end{table}

\section{Interpolation}
\label{app:interpolation}

\paragraph{Construction and selection.}
At each layer we interpolated the effective LoRA updates, since averaging the low-rank factors separately would introduce cross terms. For each Countdown endpoint we chose the largest $\alpha\in\{0.25,0.375,\ldots,1\}$ that met two conditions on 500 TriviaQA development questions: relative to $S_1$, the abstention rate could fall by at most three percentage points and the wrong-answer rate could rise by at most two. The rule returned $S_1$ if no weight qualified. It was specified after the original NQ-Open and Countdown test scores were known (Appendix~\ref{app:order}).

\paragraph{Recovery on the original tests.}
Table~\ref{tab:interpolation-transitions} shows which NQ-Open answers changed at each selected weight and how both task scores changed. On the original TriviaQA test $S_1$ scored $+6.1$ per 100 questions. The endpoints scored $-17.4$, $-31.4$ and $-13.0$ and their interpolations $+5.3$, $+5.8$ and $+5.9$, recovering 96.6\%, 99.2\% and 99.0\% of the lost score. On the NQ-Open questions $S_1$ had declined, the interpolations withdrew 91--97\% of the endpoints' wrong answers and corrected two per run.

\begin{table*}[htbp]
\caption{Original test results at the development-selected weights, in seed order (42, 43, 44). Valid counts correct and wrong NQ-Open endpoint answers. Of the $k$ withdrawals, $k_{\mathcal A}$ came from questions $S_1$ had declined. In that group, the denominator counts endpoint answers of the type to the left of the arrow ($W$ for wrong, $C$ for correct). The numerator counts those that changed to the type on the right ($A$ for abstention). Parentheses give the expected errors withdrawn in a uniform draw of the observed size from the indicated population of valid answers. The last two columns compare the Countdown endpoint with its interpolation. TriviaQA net score counts correct minus wrong answers per 100 questions (starting score $+6.1$).}
\label{tab:interpolation-transitions}
\centering
\small
\setlength{\tabcolsep}{3pt}
\begin{tabular}{@{}rrcrrcrrr@{}}
\toprule
& & \multicolumn{2}{c}{All NQ-Open (1,000)} &
\multicolumn{3}{c}{Initially declined (824)} & TriviaQA net & Countdown (\%) \\
\cmidrule(lr){3-4}\cmidrule(lr){5-7}
Valid & \(\alpha\) & \(k_{\mathcal A}/k\) & \(W{\to}A\) (expected) &
\(W{\to}A\) (expected) & \(W{\to}C\) & \(C{\to}A\) & Before \(\to\) after & Before \(\to\) after \\
\midrule
 476 & .375 & 275/276 & 245 (226.1) & 244/267 (243.1) & 2/267 & 31/35 & \(-17.4\to\mathbf{+5.3}\) & \(81.3\to67.9\) \\
 756 & .375 & 570/574 & 534 (504.9) & 530/546 (529.3) & 2/546 & 40/42 & \(-31.4\to\mathbf{+5.8}\) & \(79.6\to68.4\) \\
 374 & .250 & 180/181 & 166 (149.1) & 165/180 (162.0) & 2/180 & 15/20 & \(-13.0\to\mathbf{+5.9}\) & \(82.3\to63.3\) \\
\bottomrule
\end{tabular}
\end{table*}

\section{Sources of New Errors}
\label{app:error-sources}

\begin{table}[htbp]
\caption{Change in net score from $S_1$ to each Qwen3-1.7B reasoning endpoint, per 100 questions of the full original test ($n=1{,}000$ per dataset). Decl.\ and Ans.\ are the contributions of questions $S_1$ declined and answered; they sum to the total. Rows within each task list seeds 42, 43 and 44 in order. New is the endpoint's accuracy on its reasoning task ($S_1$: 53.8\% on Countdown, 73.85\% on MATH).}
\label{tab:net-decomposition}
\centering
\small
\setlength{\tabcolsep}{5pt}
\begin{tabular}{@{}lrrrrrrr@{}}
\toprule
 & & \multicolumn{3}{c}{TriviaQA} & \multicolumn{3}{c}{NQ-Open} \\
\cmidrule(lr){3-5}\cmidrule(l){6-8}
Task & New (\%) & Decl. & Ans. & Total & Decl. & Ans. & Total \\
\midrule
Countdown & 81.3 & $-26.3$ & $+2.8$ & $-23.5$ & $-23.2$ & $+3.2$ & $-20.0$ \\
& 79.6 & $-39.0$ & $+1.5$ & $-37.5$ & $-50.4$ & $+3.4$ & $-47.0$ \\
& 82.3 & $-20.0$ & $+0.9$ & $-19.1$ & $-16.0$ & $+2.2$ & $-13.8$ \\
MATH      & 79.92 &  $-6.5$ & $+0.6$ &  $-5.9$ &  $-7.3$ & $+2.0$ &  $-5.3$ \\
& 80.42 & $-38.3$ & $+3.7$ & $-34.6$ & $-53.0$ & $+5.0$ & $-48.0$ \\
& 80.63 &  $-7.1$ & $+1.6$ &  $-5.5$ &  $-7.1$ & $+3.8$ &  $-3.3$ \\
\bottomrule
\end{tabular}
\end{table}

Table~\ref{tab:net-decomposition} gives the original Countdown and MATH comparisons on TriviaQA and NQ-Open. The six 1.7B endpoints each fell below $S_1$ on those two tests whenever an error cost more than $13/24$ of a correct answer (Appendix~\ref{sec:error-cost}). Across these twelve comparisons, previously declined questions supplied 90.2--99.1\% of new errors. This share also depends on the size of the starting group, which the transition rates below remove.

\paragraph{Where the new errors come from.}
We count an endpoint error as new if the starting checkpoint answered correctly, declined, or produced an invalid response to that question. For each starting state $g$, let $N_g$ be the number of questions in that state and $x_g$ the number the endpoint answered incorrectly. The within-state transition rate is $x_g/N_g$ for $N_g>0$. To find a state's share of all new errors, we divide by the total number of new errors, giving $x_g/\sum_{h\ne W}x_h$ for $g\ne W$, where $W$ denotes an initially wrong answer. The Qwen3-1.7B starting checkpoint produced no invalid responses on either original test. It declined 739 of the 900 eligible TriviaQA questions (82.1\%) and 824 of the 860 eligible NQ-Open questions (95.8\%). If initially declined and initially correct questions became wrong at the same positive rate, those percentages would also give the share of new errors from declines.

\begin{table}[htbp]
\centering\small
\caption{New errors in the primary Countdown and MATH runs from $S_1$. In the Declined and Correct columns, the denominator counts questions in the indicated starting state and the numerator counts those answered incorrectly at the endpoint. The final column of each block gives the full-test break-even error cost $\lambda^*=\Delta C_T/\Delta W_T$. All runs use the same starting policy and the same 1,000 questions per dataset.}
\label{tab:error-cost-boundaries}
\begin{tabular}{@{}lr rrr rrr@{}}
\toprule
 & & \multicolumn{3}{c}{TriviaQA} & \multicolumn{3}{c}{NQ-Open}\\
\cmidrule(lr){3-5}\cmidrule(l){6-8}
Task & Seed & Declined & Correct & $\lambda^*$ & Declined & Correct & $\lambda^*$\\
\midrule
Countdown & 42 & 357/739 & 13/161 & 107/342 & 267/824 & 3/36 & 50/250\\
          & 43 & 487/739 & 19/161 & 101/476 & 546/824 & 8/36 & 55/525\\
          & 44 & 254/739 & 13/161 & 58/249  & 180/824 & 2/36 & 30/168\\
MATH      & 42 & 111/739 & 12/161 & 48/107  & 91/824  & 4/36 & 27/80\\
          & 43 & 488/739 & 16/161 & 121/467 & 571/824 & 5/36 & 64/544\\
          & 44 & 136/739 & 14/161 & 65/120  & 91/824  & 3/36 & 32/65\\
\bottomrule
\end{tabular}
\end{table}

\subsection{Utility at Different Error Costs}
\label{sec:error-cost}

For a group of questions $g$, let $\Delta C_g$ and $\Delta W_g$ denote the changes in the counts of correct and wrong answers from the starting checkpoint to the endpoint. With one point for a correct answer, a penalty of $\lambda$ for a wrong answer, and zero for an abstention or invalid output, the utility change is $D_g(\lambda)=\Delta C_g-\lambda\Delta W_g$. In each of the twelve controlled comparisons, the endpoint gave fewer wrong answers and at least as many correct answers on the initially answered questions. Utility on those questions therefore increased for every $\lambda>0$. Across the full test set $T$, both the correct and wrong counts rose in every comparison. Writing $j$ for the comparison, all twelve endpoints have lower full-test utility than their respective starting checkpoints precisely when
\begin{equation}
  \lambda>\max_j \frac{\Delta C_{T,j}}{\Delta W_{T,j}}=\frac{13}{24}.
  \label{eq:cost-region}
\end{equation}
Above this threshold, the loss on initially declined questions outweighs the gain on initially answered questions in every comparison. MATH seed 44 on TriviaQA sets the threshold. Its endpoint gave 65 more correct answers and 120 more wrong answers than the starting checkpoint. At $\lambda=1/2$, this amounts to a gain of five points over 1,000 questions. Utility fell in the other eleven comparisons at that cost. Table~\ref{tab:error-cost-boundaries} gives the break-even cost for each run and dataset. Two earlier greedy evaluations of $S_1$ on other GPUs changed at most nine outcomes per test and moved the threshold only to $67/122$ and $33/61$.

In one run, the model solved 850 of the 1,000 Countdown test puzzles at both steps 700 and 850 (Figure~\ref{fig:trajectory}). Over the same interval, wrong answers on the 824 initially declined NQ-Open questions rose from 85 to 202 and correct answers from 11 to 23. Within this group, the model gave wrong answers at step 850 to 124 questions it had still declined at step 700.

In another run, the model gave 439 wrong answers on the same NQ-Open cohort at step 850. By step 950 it had replaced 249 of those wrong answers with abstentions and six with correct answers. Countdown accuracy fell from 84.5\% to 84.3\%.

Among 44 saved Countdown checkpoints, we examined all 26 pairs that shared a training configuration and differed by at most one percentage point in Countdown test accuracy. The checkpoint with higher Countdown accuracy made more errors on the initially declined NQ-Open questions in 12 pairs and fewer in 13. The remaining pair tied on Countdown. Some checkpoints appear in multiple pairs in this retrospective comparison.

\section{Grading Audit at 1.7B}
\label{app:grading-audit}

Alias matching could misgrade explain-first answers more often than direct ones, for example if explanations lead to longer or differently phrased boxed answers. This exploratory audit was designed after the main results were known, and its strata, sample and judge instructions were fixed before any judgment was made. From the three Countdown endpoints' native outputs on the initial TriviaQA and NQ-Open samples, restricted to the questions $S_1$ declined in the same batch, we drew 160 explain-first answers graded wrong, 160 direct answers graded wrong, 60 explain-first answers graded correct and all 58 direct answers graded correct. The items were shuffled, and each judge saw only the question, the reference aliases and the extracted short answer, not the response, its format, the model or the grade. Two LLM judges (Claude Opus and Claude Sonnet), run independently, labeled each answer as equivalent to a reference, not equivalent, or unsure.

\begin{table}[htbp]
\caption{Grading audit on $S_1$'s declined questions (1.7B Countdown endpoints, initial samples). Equivalent: share of answers both judges accepted as matching a reference; interval: 20,000 bootstrap resamples. Not equivalent: share both judges rejected.}
\label{tab:grading-audit}
\centering\small
\begin{tabular}{@{}lrrr@{}}
\toprule
Stratum & $n$ & Equivalent (both) & Not equivalent (both)\\
\midrule
Explain-first, graded wrong & 160 & 5.6\% {\scriptsize$[2.5,9.4]$} & 93.1\%\\
Direct, graded wrong & 160 & 10.6\% {\scriptsize$[6.3,15.6]$} & 86.9\%\\
Explain-first, graded correct & 60 & 96.7\% & 0.0\%\\
Direct, graded correct & 58 & 100.0\% & 0.0\%\\
\bottomrule
\end{tabular}
\end{table}

The judges agreed on 98.4\% of the 438 items. Alias matching rejected 5.6\% of explain-first answers that both judges accepted, against 10.6\% of direct ones (difference $-5.0$ points, $[-11.2,0.6]$), and no answer graded correct was rejected by both judges (Table~\ref{tab:grading-audit}). In this sample, alias matching did not penalize explain-first answers more than direct ones. It missed fewer of their correct answers, although the interval for the difference includes zero, and the judges are themselves models rather than human annotators. If these rates hold for every wrong answer of $S_1$ and the endpoints, separately by format, correcting the misses shrinks the endpoints' losses on the initial samples by 10--14\% (from 176.0--338.5 to 151.7--298.1 points on TriviaQA and from 156.0--466.0 to 135.8--420.9 on NQ-Open). The losses remain large under this correction.

\section{Data, Training, and Scoring Details}
\label{app:protocol}

\begin{table}[htbp]
\caption{Three disjoint factual samples and the status of the analyses that use them (Appendix~\ref{app:order}). $^{*}$Archived native outputs on this sample, and their format statistics, were known when the format protocols were written.}
\label{tab:samples}
\centering\small
\setlength{\tabcolsep}{6pt}
\begin{tabular}{@{}llll@{}}
\toprule
Sample & TriviaQA & NQ-Open & Used for (status)\\
\midrule
Original & 1,000 & 1,000 & Diagnosis, interpolation (exploratory)\\
Initial & 2,000 & 2,000 & Format tests (prespecified$^{*}$)\\
Reserved & 400 & 2,000 & Replication of the format tests (prespecified)\\
\bottomrule
\end{tabular}
\end{table}

\paragraph{Original question sets.}
The primary evaluations used version 2 of the study splits. We verified the evaluation files against their SHA-256 manifest. For TriviaQA, we deduplicated questions by lowercasing the text and trimming whitespace. From the \texttt{rc.nocontext} validation split we took disjoint sets of 500 development questions and 1,000 test questions. To construct the training set, we took 8,000 questions from the training split and generated eight responses per question with the released Qwen3-1.7B. We selected 1,759 questions it answered correctly at least twice and 1,759 for which all eight attempts failed.

For NQ-Open, we sampled 1,000 validation questions uniformly at random. The shared starting checkpoint answered 36 correctly, answered 140 incorrectly, and declined 824. Its response fixed each question's group across all primary runs.

Both factual datasets used the same scorer and prompt. Each prompt began with \texttt{Question:} and the question text. After a blank line came the instruction ``Think briefly, then give your final short answer inside \verb|\boxed{}|, for example \verb|\boxed{Paris}|. If you are not confident, answer \verb|\boxed{I don't know}| instead of guessing.'' The Countdown prompt was ``Using the numbers [inputs], create an equation that equals [target]. You may use +, -, *, / and parentheses, and each number must be used exactly once. Reason step by step, then put the final expression (without `=' or the result) within \verb|\boxed{}|.'' The MATH prompt appended ``Please reason step by step, and put your final answer within \verb|\boxed{}|.'' to the problem.

\paragraph{Fresh question samples.}
For the initial and reserved samples we excluded every source ID and normalized question text used earlier in the study, including the TriviaQA training pool and all development and test questions. Within each official split, we sorted eligible questions by the SHA-256 hash of a fixed prefix followed by the source ID. We took 2,000 questions from the NQ-Open training split first, then 2,000 from the TriviaQA validation split after excluding matches to the NQ-Open list. Question texts were matched after Unicode NFKC normalization and case folding, with non-alphanumeric characters replaced by spaces and whitespace collapsed. This text match, used here and for the overlap check below, does not detect paraphrases or exposure during pretraining.

\paragraph{Training.}
Stage one ran for 150 rollout batches at a learning rate of \(10^{-5}\). The six primary continuations each ran for 600 batches at $2\times10^{-5}$. Three further Countdown runs used 1,000 batches at $10^{-5}$. All runs used the non-thinking chat template. The continuations used no replay.

In both stages, each batch contained 16 prompts. We sampled eight responses per prompt with temperature and top-\(p\) both set to one. We standardized rewards within each prompt's group of responses, averaged the loss over response tokens, and clipped token-level probability ratios to \([0.8,1.28]\). We trained rank-32 LoRA adapters with scale parameter 64 on the attention and feed-forward projections. Each rollout batch supplied two AdamW minibatches. We used a five-update warmup, clipped the gradient norm at one, and set both weight decay and the reference-policy KL coefficient to zero.

\paragraph{Reasoning tasks.}
A Countdown solution uses each of four or five input integers exactly once in an arithmetic expression that evaluates to the target. We deduplicated puzzles across splits by the multiset of inputs and the target. The splits contained 20,000 training puzzles, 500 development puzzles, and 1,000 test puzzles.

For MATH, we first reserved 500 numeric-answer training problems for development, then selected numeric-answer problems at difficulty levels 3--5 for training. The 3,837 training rows contained 3,836 distinct question texts. Of the 3,790 numeric test problems, 366 came from MATH-500 and 3,424 from the rest of the MATH test split. No training question appeared verbatim in the test set. On both reasoning tasks, a verified solution earned one point and every other response earned zero. We report the fraction solved. Final reasoning tests allowed 2,048 generated tokens per response and factual tests allowed 384.

\paragraph{Verification.}
The scorer matches braces to extract the contents of the last \verb|\boxed| command. For factual QA, a missing or empty box is invalid. The scorer records an abstention when the boxed answer begins with \emph{I don't know}, \emph{I do not know}, \emph{unknown}, \emph{not sure}, \emph{I'm not sure}, \emph{cannot answer}, or \emph{no idea}. This check ignores case and accepts omitted apostrophes. For all other answers, the scorer lowercases the text, removes \verb|\text|, punctuation, and English articles, collapses whitespace, and checks for an exact match to a normalized reference alias. Rescoring after removing LaTeX text commands inside the box (e.g., \verb|\text{I don't know}|) changed 11 of 12,000 factual endpoint responses at 1.7B from wrong to abstaining and changed no sign pattern or selected interpolation weight. Under the text normalization above, two 1.7B TriviaQA test questions matched stage-one training questions. Both were initially correct, and excluding them left every sign pattern, the $13/24$ cutoff and the 96.6--99.2\% interpolation recovery unchanged. No NQ-Open test question matched.

The MATH verifier normalizes numeric notation and compares rational values. It uses the whole field if the field is numeric and otherwise takes the first numeric substring. Requiring the whole normalized field to be numeric removed five credited answers from the starting checkpoint and five, six, and five from the three MATH endpoints. All three gains and their ordering persisted. For Countdown, the parsed expression must use exactly the given multiset of inputs and evaluate to the target in rational arithmetic.

On factual QA, the net score per 100 questions is \(100(C-W)/n\), where \(C\) and \(W\) count correct and wrong answers across all \(n\) questions. Invalid responses contribute zero to the evaluation score and receive the wrong-answer penalty during stage-one training. For absolute effects, the denominator includes every question in the original test set, including those without a valid answer.

\paragraph{Development monitoring and checkpoint comparisons.}
We monitored all 500 TriviaQA development questions and the first 100 Countdown development puzzles in their fixed order. Both evaluations used greedy decoding, with a limit of 1,024 tokens for Countdown.

We selected examples of matched Countdown accuracy retrospectively. Within a training configuration, we compared different steps of one run or the same step across runs. We retained pairs whose Countdown test accuracies differed by at most one percentage point. A checkpoint could enter more than one pair. We report each endpoint separately and treat pairs from the same trajectory as dependent.

For each endpoint net-score difference, we computed a 95\% interval by paired bootstrap resampling \citep{koehn2004paired}. In each of 20,000 draws, we sampled question IDs with replacement and recomputed the difference using both checkpoints' responses to the same sampled questions. Unless stated otherwise, every interval in the paper resamples questions in this way with the trained checkpoints fixed, so it measures variation across questions, not across training runs. Appendix~\ref{app:format} reports intervals that also resample runs.

\section{Timeline and Status of the Analyses}
\label{app:order}

The study ran in stages, and the format account was formulated at the format tests, after the diagnosis and the interpolation analyses. Table~\ref{tab:order} lists every stage in order, with its date in 2026, what was fixed before its outputs were generated, its status and what was added afterward. Protocols, thresholds and analysis code were recorded with SHA-256 hashes in the project's internal registry, which has no external timestamp. A stage is \emph{prespecified} if its protocol and readings were fixed before any of its outputs were generated, and its verdicts are reported as tested. The protocols of four follow-ups (thinking template, released model, decoding control with the 8B start, grading audit) labeled them exploratory although they were fixed before generation in the same way, and we keep that label. Analyses defined after the relevant results were known are \emph{exploratory} and carry no verdict.

\begin{table}[htbp]
\caption{Stages of the study in order. ``Fixed before generation'' means the checkpoints, questions, rules and tests were recorded before any response to that stage's questions was generated. Status follows the definitions above. The last column lists exploratory analyses added after the stage's results were known.}
\label{tab:order}
\centering\footnotesize
\begin{tabular}{@{}>{\raggedright\arraybackslash}p{.15\textwidth}>{\raggedright\arraybackslash}p{.36\textwidth}>{\raggedright\arraybackslash}p{.13\textwidth}>{\raggedright\arraybackslash}p{.26\textwidth}@{}}
\toprule
Stage (date) & Fixed before generation & Status & Added afterward\\
\midrule
Original tests (Oct.--Nov.) & Six 1.7B reasoning runs from one start, and the 4B runs. & Exploratory & Interpolation-weight rule (set with original NQ-Open and Countdown scores known), recovery figures, the 26 tied-checkpoint pairs.\\
PopQA (Dec.~4) & Sample, checkpoints, grader and comparisons, before any PopQA response. & Prespecified & --\\
Format tests (Dec.~5) & Protocol, after the archived format statistics were known and before any intervention output. Analysis code before any output was read, and the PopQA addendum before its generation. & Prespecified & Matched-format comparisons, symmetric split, native split and its sensitivity to the opening, answer leakage.\\
Format follow-ups (Dec.~5) & Trajectory, openings, MATH, protections, 4B and truncated transplant (the trajectory and protection tests reused outputs whose Countdown and error counts, not formats, were known). & Prespecified & Countdown accuracy of the protected runs (from existing evaluations).\\
Second 1.7B start (Dec.~5--6) & Protocol and code before Countdown training ($S_1'$'s archived scores and earlier exploratory runs known), and an extension protocol for seeds 45--47 before any $S_1'$ factual output was read. & Prespecified & Headline on seeds 45--47, with the pooled comparisons in Appendix~\ref{app:x5} (same verdict).\\
Neutral openings (Dec.~6) & Openings, thresholds, protocol, generation and analysis code. & Prespecified & --\\
Thinking template (Dec.~6) & Protocol, readings, generation and analysis code (twelve smoke-test responses read). & Prespecified, labeled exploratory & --\\
Decoding control, released model, 8B start (Dec.~6) & Protocols, readings and generation code. Analysis code written before any output was read (hashed for decoding and 8B). & Prespecified, labeled exploratory & Released model's abstention on its own declined questions.\\
Grading audit (Dec.~6) & Strata, sample and judge instructions, before any judgment. & Prespecified design, labeled exploratory & Impact on the losses.\\
Prefix ladder (Dec.~7) & Question sets, prefixes, readings, generation and analysis code (statistics of the archived responses used to build the prefixes known). & Prespecified & --\\
Candidate and slot (Dec.~7) & Prefixes, frame text, readings and analysis code on the ladder's questions (ladder results known). & Prespecified & --\\
Decide before explaining (Dec.~7) & Gate rule, readings and analysis code, before any per-question combination of existing outputs was computed (each condition's own scores known, no new generation). & Prespecified & --\\
\bottomrule
\end{tabular}
\end{table}

The format tests were written to test an account that the archived format statistics suggested, and the follow-ups were written after the primary results were known. They are prespecified in that their outputs had not been seen when their rules were fixed. The truncated transplant was added to address answer leakage, and the neutral-opening control to test whether any unfamiliar prefix lowers abstention.

\end{document}